\documentclass[11pt]{article}

\usepackage[margin=1in]{geometry}
\usepackage{amsmath,amssymb,amsthm,mathtools}
\usepackage{algpseudocode}
\usepackage{booktabs,comment,enumitem,float,microtype}
\usepackage[numbers,sort&compress]{natbib}
\usepackage{xcolor}
\definecolor{plotblue}{RGB}{0,114,178}
\definecolor{plotvermillion}{RGB}{213,94,0}
\definecolor{revisionpurple}{RGB}{128,0,128}
\usepackage{pgfplots}
\usepackage{authblk}
\pgfplotsset{compat=1.18}
\usepgfplotslibrary{groupplots}
\ifdefined\submissioncopy
  \usepackage[hidelinks]{hyperref}
\else
  \usepackage[colorlinks=true,allcolors=blue!55!black]{hyperref}
\fi
\usepackage[nameinlink,capitalise,noabbrev]{cleveref}

\floatstyle{ruled}
\newfloat{algorithm}{tbp}{loa}
\floatname{algorithm}{Algorithm}

\newtheorem{theorem}{Theorem}[section]
\newtheorem{proposition}[theorem]{Proposition}
\newtheorem{lemma}[theorem]{Lemma}
\theoremstyle{definition}
\newtheorem{definition}[theorem]{Definition}
\theoremstyle{remark}
\newtheorem{remark}[theorem]{Remark}

\newcommand{\R}{\mathbb R}
\newcommand{\E}{\mathbb E}
\newcommand{\KL}{\operatorname{KL}}
\newcommand{\argmaxx}{\operatorname*{arg\,max}}
\newcommand{\argminn}{\operatorname*{arg\,min}}
\newcommand{\simplex}{\Delta}
\newcommand{\ellobs}{\ell}
\newcommand{\SSE}{\operatorname{SSE}}
\newcommand{\cR}{\mathcal R}
\newcommand{\cT}{\mathcal T}

\title{Hartigan-EM: One-Sample Profiled Updates for Expectation-Maximization}
\author[1]{Amnon Balanov}
\author[1]{Tamir Bendory}
\author[2]{Roy R. Lederman}
\author[3]{Gilles Mordant}
 
\affil[1]{Department of Electrical and Computer Engineering,
    Technion--Israel Institute of Technology, Haifa, Israel}
\affil[2]{Department of Statistics and Data Science,
    Yale University, New Haven, CT, USA}
\affil[3]{Applied and Computational Mathematics,
    Yale University, New Haven, CT, USA}
\date{\today}

\begin{document}
\maketitle

\begin{abstract}
The classical Expectation-Maximization (EM) algorithm alternates between fitting the latent distributions and the shared model parameter $\theta$. In high dimensions, EM can stall at poor fixed points even when jointly changing one observation's responsibility vector (soft allocation) and $\theta$ would improve the empirical likelihood.
  Inspired by the difference between Lloyd's and Hartigan's algorithms for $k$-means, we propose Hartigan-EM (H-EM) for latent-variable models whose complete-data likelihood factorizes over observations. H-EM updates one latent distribution at a time after profiling out $\theta$ by maximization. It then refits $\theta$ and refreshes all latent distributions.
  Accepted updates never decrease the observed log-likelihood. Exact H-EM escapes an EM fixed point if changing one latent distribution raises the evidence lower bound (ELBO) after refitting $\theta$. For a class of exponential-family models, we derive an exact expression for the likelihood gain.
  For fixed-weight Gaussian mixtures with known spherical covariance, we derive the profiled objective and provide a monotone iterative method for the update. We give a sufficient condition, in terms of the sample diameter, variance, and fitted component masses, for an EM fixed point to remain fixed under H-EM.
  The link between H-EM and Hartigan's algorithm is analogous to that between EM and Lloyd's algorithm. We prove that, as the variance tends to zero and the initial means approach the centroids of a Lloyd fixed partition, an H-EM update becomes a Hartigan relocation followed by a Lloyd reassignment, provided the best destination and the nearest-centroid assignments are unique.
  Numerical experiments show that, in some high-dimensional settings, H-EM improves held-out log-likelihood and outperform EM restarts under the same computational budget.
\end{abstract}

\section{Introduction}
\label{sec:introduction}

Clustering is among the most fundamental tasks in data science. Given a set
of data points $x_1,\ldots,x_n\in\mathbb R^d$, the aim is to organize them
into a certain number of clusters, ensuring that the points in a cluster are
more similar to one another than to points in different clusters. The most
classical approach, rooted in maximum likelihood for Gaussian mixture models,
attempts to minimize the average squared distance between each point and the
mean of the cluster to which it belongs. This leads to the classical
$k$-means algorithm or Lloyd's algorithm, which we recall in Section~\ref{sec:lloyd-hartigan}.
\medskip

Half a century ago, Hartigan proposed a variation of $k$-means \cite{hartigan1975clustering,hartigan1979as136} (see
Section~\ref{sec:lloyd-hartigan} as well) which the authors recently showed to be
better behaved in the high-dimensional, high-noise case
\citep{lederman2026catastrophic}. Indeed, owing to high-dimensional
concentration effects, the impact of a sample point on its cluster center can
be sufficient to force the $k$-means algorithm to stall immediately, while
Hartigan's algorithm can still improve the same objective. The reason is that
Lloyd judges
an observation using a centroid influenced by that observation,
whereas Hartigan removes the observation and refits the affected centroids
before judging the move.
Even though Hartigan's algorithm is less well known than the k-means algorithm, its practical importance need not be underestimated. Indeed, a variant of it is the default algorithm of the \texttt{kmeans}
clustering function in \textsf{R} \citep{hartigan1979as136}. 

\medskip

Importantly, $k$-means can be seen as a small-noise limiting case of the
expectation--maximization algorithm (Section~\ref{sec:neal-hinton}). This
parallel raises the question
\begin{center}
\textit{
How can expectation--maximization be improved by incorporating Hartigan's ideas?
}
\end{center}

\bgroup
In this paper, we answer this question by introducing Hartigan--EM (H-EM).
For a selected observation, H-EM changes its latent distribution while
refitting the shared parameter, and then performs an ordinary E-step. In
mixture models, this is a soft version of Hartigan's rule: the responsibilities
of one observation are changed and the component parameters are refitted
before the update is judged. Although the profiled update concerns one
observation, the parameter refit and the final E-step can change the entire
fit and algorithm trajectory. Importantly, H-EM can be naturally combined with ordinary EM. In our experiments, we apply it
after EM has converged and repeat until the search finds no further
improvement.

Our main contributions are listed below.

\begin{enumerate}[leftmargin=*,label=(\roman*)]
\item (Monotonicity in likelihood)
As in standard EM, we show that every accepted H-EM update leaves the observed likelihood
unchanged or increases it. However, at an EM fixed point, the exact update gives a
strict increase whenever changing one latent distribution together with the
parameter increases the free energy. H-EM therefore has a stronger stopping
condition than ordinary EM. We also give an exact expression for the
likelihood gain in a class of exponential-family models and relate H-EM to EM
with one latent variable integrated out.

\item (Simple update) For fixed-weight isotropic Gaussian mixtures, we derive the profiled
objective and a monotone iterative method for the responsibility update. We
establish a sufficient condition under which H-EM cannot improve an EM fixed
point and show that the relevant scale is dimension relative to component
size. 

\item (Small variance limit) In the same Gaussian mixture model, we prove that an H-EM update becomes a Hartigan
relocation followed by a Lloyd reassignment,  as the variance parameter tends to zero.

\item (Improvement particularly in high dimensions) The experiments show that H-EM most often finds an improving update (of the empirical likelihood) when
the dimension is large relative to the sample size. In some high-dimensional
settings, H-EM also improves the log-likelihood of an independent sample drawn from the same model: a held-out likelihood. 

\end{enumerate}
\egroup

Before developing our proposed algorithm in Section~\ref{sec:analysis}, we first provide the
required preliminaries in Section~\ref{sec:preliminaries}.
In Section~\ref{sec:gaussian-analysis}, we specialize the algorithm to the GMM case and
show its performance in Section~\ref{sec:numerical}. We discuss potential extensions and future work in Section~\ref{sec:discussion}.

\section{Preliminaries}
\label{sec:preliminaries}

This section recalls the classical clustering algorithms and introduces our
notation. The first subsection isolates the difference between Lloyd's
and Hartigan's algorithms that motivates the paper. The remaining subsections
describe  EM as coordinate ascent on an objective function.

\subsection{Lloyd's and Hartigan's algorithms}
\label{sec:lloyd-hartigan}

Write $[m]=\{1,\ldots,m\}$.  Let $x_1,\ldots,x_n\in\R^d$.  A partition $P=(C_1,\ldots,C_K)$ of $[n]$ has nonempty cells, centroids
\begin{equation}
\mu_k(P)=\frac{1}{|C_k|}\sum_{i\in C_k}x_i,
\label{eq:centroid}
\end{equation}
and the profiled squared-error objective
\begin{equation}
\SSE(P)=\sum_{k=1}^K\sum_{i\in C_k}
\lVert x_i-\mu_k(P)\rVert^2.
\label{eq:sse}
\end{equation}

\paragraph{Lloyd's Algorithm: Simultaneous Assignment and Refitting.}
\bgroup
Given a partition $P$, let $c_i$ denote the current label of observation $i$, so that
$i\in C_{c_i}$. Lloyd's algorithm assigns every observation to a nearest
current centroid and then recomputes the centroids
\citep{lloyd1982least,forgy1965cluster}:
\begin{equation}
\begin{gathered}
c_i^+\in\argminn_{k\in[K]}
\lVert x_i-\mu_k(P)\rVert^2,
\qquad i\in[n],\\
C_k^+=\{i\in[n]:c_i^+=k\},
\qquad
P^+=(C_1^+,\ldots,C_K^+).
\end{gathered}
\label{eq:lloyd-map}
\end{equation}
If the current label is among the minimizers, retain it. Otherwise, choose a minimizing label using a fixed rule to break ties. The algorithm alternates between reassigning all observations according to \eqref{eq:lloyd-map} and recomputing the centroids by \eqref{eq:centroid}. The assignment
is optimal with the centroids fixed, and the centroid update is optimal with
the partition fixed. Consequently,  $\SSE(P^+)\le\SSE(P)$. The decision for
$x_i$, however, is made using a centroid that includes $x_i$ whenever
$i\in C_k$. This self-inclusion is a
key distinction addressed by
Hartigan's criterion: the move is evaluated after removing $x_i$ from its
source cell and refitting both affected centroids.
\egroup

\paragraph{Hartigan's Algorithm: Sequential One-Sample Relocation.}

Hartigan's algorithm considers one observation $i$ at a time. If its source cell is a singleton, the observation is skipped. Otherwise, the Hartigan weighted distance to cell $C_j$ is given by 
\begin{equation}
\Delta_\mathrm{H}^2(i,C_j) \coloneqq
\begin{cases}
\frac{|C_j^{}|}{|C_j|-1}\,\|x_i-{\mu}_j^{}\|^2, & \text{if } i\in C_j^{},\\[3pt]
\frac{|C_j|}{|C_j|+1}\,\|x_i-{\mu}_j^{}\|^2, & \text{if } i\notin C_j^{},
\end{cases}
\label{eq:hartigan_distance}
\end{equation}
where $\mu_k$ is the centroid defined in Equation (\ref{eq:centroid}) with the partition silenced in the notation.
We assume that $|C_j|>0$ for all clusters considered.
The reweighting mitigates the dependence between a point and the centroid it is assigned to, as the point is used to compute the centroid.
\bgroup
For the selected observation $i$, Hartigan's algorithm instead chooses its
updated label using the weighted distances:
\begin{equation}
c_i^+\in\argminn_{k\in[K]}
\Delta_\mathrm{H}^2(i,C_k),
\qquad
P^+=P^{i\to c_i^+}.
\label{eq:hartigan-map}
\end{equation}
As above, $c_i$ is the current label, and we set $c_i^+=c_i$ when the
current label is a minimizer. Here $P^{i\to c_i^+}$ denotes the partition
obtained by moving observation $i$ to cluster $C_{c_i^+}$.
\egroup

\begin{remark}\label{rem:hartigan-greedy}
Suppose $i\in C_c$ and $|C_c|>1$. For every destination $k$,
\[
  \SSE(P^{i\to k})-\SSE(P)
  =\Delta_{\mathrm H}^2(i,C_k)-\Delta_{\mathrm H}^2(i,C_c).
\]
The second term is independent of $k$. Thus minimizing the weighted
distance in \eqref{eq:hartigan-map} is equivalent to choosing the relocation
with the smallest squared error after refitting the affected centroids.
\end{remark}

Lloyd's and Hartigan's algorithms therefore optimize the same objective but use different local tests.  Lloyd's algorithm asks to which centroid $x_i$ is nearest before refitting.  Hartigan's algorithm asks which refitted partition is best after changing $x_i$.  Every partition with no improving Hartigan relocation is also a fixed point of Lloyd's algorithm, provided ties are resolved by retaining the current label. The converse need not hold: a Lloyd fixed point may still admit a relocation that decreases the squared-error objective after refitting the centroids \citep{telgarsky2010hartigan,lederman2026catastrophic}.
Removing $x_i$ eliminates its self-influence on the source centroid. The
destination correction is another part of Hartigan's test: together, the
removal and insertion factors in \eqref{eq:hartigan_distance} give the exact
change in squared error after both affected centroids are refitted.

\subsection{EM as optimization over latent distributions}
\label{sec:neal-hinton}

We now turn to the EM algorithm and provide the necessary background before introducing our method.
Let $z_i$ be the latent variable associated with observation $x_i$, and let $\theta\in\Theta$ be an unknown parameter shared across observations.  We assume that the complete-data pairs $(x_i,z_i)$ are independent under $p_\theta$, so that
\begin{equation}
p_\theta(x,z)=\prod_{i=1}^n p_\theta(x_i,z_i).
\label{eq:complete-factorization}
\end{equation}

As the latent variables are not observed, the observed-data density is obtained by marginalizing the latent variable:
\begin{equation}
f_\theta(x_i)=\int p_\theta(x_i,z_i)\,dz_i,
\label{eq:observed-density}
\end{equation}
with the integral replaced by a sum when $z_i$ is discrete.
The observed log-likelihood is thus
\begin{equation}
\ellobs(\theta)=\sum_{i=1}^n\log f_\theta(x_i).
\label{eq:observed-likelihood}
\end{equation}

The posterior distribution is given by Bayes' rule:
\[
p_\theta(z_i\mid x_i)=\frac{p_\theta(x_i,z_i)}{f_\theta(x_i)}.
\]

A convenient interpretation of  EM \citep{dempster1977em} due to \cite{neal1998view} is that the algorithm is 
  maximizing a lower bound on the observed log-likelihood via block-coordinate ascent.
For each observation, let $\cR_i$ be the
class of probability distributions on the space of the latent variable
$z_i$ over which we optimize. 
For instance, in finite mixtures with $K$ components, $\cR_i$ is simply the probability
simplex
\begin{equation}
\cR_i=\simplex_K
=\left\{u\in\R_+^K:\sum_{k=1}^K u_k=1\right\},
\label{eq:simplex}
\end{equation}
and $r_i$ is the vector of responsibilities for observation $i$.
In general, we allow all distributions for which the free
energy below is well defined, and assume this class contains the exact
posterior $p_\theta(z_i\mid x_i)$ for every $\theta\in\Theta$.
Choose $r_i\in\cR_i$ and write $r=\prod_ir_i$.  The notation
$(r_{-i},u)$ means that $r_i$ is replaced by $u\in\cR_i$.

Following the formulation of EM by \citet{neal1998view}, define the free energy
\begin{equation}
\label{eq:free-energy}
F(r,\theta)
=\sum_{i=1}^n
\left[
\E_{z_i\sim r_i}\log p_\theta(x_i,z_i)+H(r_i)
\right],
\end{equation}
where $H(r_i)=-\E_{z_i\sim r_i}\log r_i(z_i)$.  
The quantity $F(r,\theta)$ is called the evidence lower bound (ELBO). We now recall a classical result.

It is a classical fact that the EM algorithm can be viewed as coordinate ascent on $F(r,\theta)$.
Starting from a candidate $\theta^{(0)}$, the algoithm thus alternates between the following
steps:

\begin{enumerate}
    \item $r^{(t+1)} \in \arg\max_r F\big(r,\theta^{(t)}\big)$ (E-step);
    \item $\theta^{(t+1)} \in \arg\max_\theta F\big(r^{(t+1)},\theta\big)$ (M-step).
\end{enumerate}

\begin{lemma}[Samplewise free-energy identity]
\label{lem:free-energy-identity}
For every admissible $(r,\theta)$,
\begin{equation}
\ellobs(\theta)-F(r,\theta)
=\sum_{i=1}^n
\KL\!\left(
r_i\,\middle\|\,p_\theta(z_i\mid x_i)
\right)
\ge0.
\label{eq:free-energy-identity}
\end{equation}
Equality holds if and only if each $r_i$ and its posterior are equal as distributions.
\end{lemma}

\begin{proof}
For each observation, Bayes' rule gives
\[
\log p_\theta(z_i\mid x_i)
=\log p_\theta(x_i,z_i)-\log f_\theta(x_i).
\]
Insert this expression into $\KL(r_i\|\ p_\theta(z_i\!\mid\! x_i))$, use $H(r_i)=-\E_{r_i}\log r_i$, and then sum over $i$.   Furthermore, the KL divergence is nonnegative. It is null if and only if its two arguments are the same distribution.
\end{proof}

\begin{definition}
\label{def: PostTight}
A state $(r,\theta)$ is \emph{posterior-tight} when
\begin{equation}
r\in\argmaxx_v F(v,\theta),
\qquad r_i(z_i)=p_\theta(z_i\mid x_i),\quad i=1,\ldots,n.
\label{eq:posterior-map}
\end{equation}
\end{definition}
At such a state, the free-energy identity gives
\begin{equation}
F(r,\theta)=\ellobs(\theta).
\label{eq:posterior-tightness}
\end{equation}

{
After an exact E-step, the M-step and the free-energy bound give
\[
\ellobs(\theta^{(t+1)})
\ge F(r^{(t+1)},\theta^{(t+1)})
\ge F(r^{(t+1)},\theta^{(t)})
=\ellobs(\theta^{(t)}).
\]
Therefore, if the log-likelihood is bounded above, the objective function values converge.
Before proposing our new approach, we present key results on the methods and algorithms described above, which we contrast with the method we propose.   }

\subsection{Comparison with existing work}

The difference between Lloyd's and Hartigan's algorithms
was studied by \citet{telgarsky2010hartigan}. They showed that a partition
can be fixed under Lloyd's algorithm even though moving one observation
and refitting the affected centroids decreases the $k$-means objective.
Our update uses the same distinction for EM: one latent distribution is changed
while the shared parameter is refitted, and an ordinary E-step is then
performed. Under the assumptions of \cref{sec:hard-limit}, we show that
the small-variance limit of our approach in a Gaussian mixture model is
a Hartigan relocation followed by a Lloyd assignment.

Classification EM \citep{celeux1992cem} alternates parameter fitting with hard classification. The $k$-MLE algorithm gives a related hard-assignment
procedure for mixtures of exponential families, and a Hartigan version
has also been proposed \citep{nielsen2012kmle,saintjean2014hartigan}.
These methods assign each observation to a single component and optimize
the likelihood of the observations together with those assigned labels.
This objective differs from the observed-data likelihood, which sums
over all possible component labels. In Hartigan-EM, the updated
responsibility need not be hard. Our acceptance condition is expressed
in terms of the free energy. When the update starts immediately after
an exact E-step, this condition guarantees that the observed-data
likelihood does not decrease.

In the incremental formulation of \citet{neal1998view}, one local latent
distribution is updated at a time while the model parameter is kept
fixed. 
In our approach, the common parameter $\theta$ is refitted as the 
latent distribution of the selected point $i$ varies. At an EM fixed point, an incremental E-step
leaves that latent distribution unchanged, whereas our profiled update may
change it.

We will relate H-EM's exact parameter updates to alternating
expectation-conditional maximization in \cref{sec:aecm-relation}.

Other extensions of EM reorganize the parameter updates
\citep{meng1993ecm,liu1994ecme,fessler1994sage}.
Component-wise EM updates one mixture component at a time
\citep{celeux2001component}. Deterministic annealing introduces a
temperature into the free energy \citep{ueda1998daem}, while
split-and-merge EM changes several components together
\citep{ueda2000splitmerge}. Our update instead selects an observation
and changes its latent distribution while refitting the shared parameter,
without changing the model, the objective, or the set of components.

\section{The Hartigan EM algorithm}
\label{sec:analysis}

With these elements at hand, we are ready to introduce the Hartigan-EM
(H-EM) update. It is applied immediately after an exact E-step.
The update can be intertwined with ordinary EM iterations. In practice, we often use it as a rescue step: run EM
to convergence, search the observations for an improving profiled update,
resume EM after an accepted update, and repeat until no improvement is found.

\bgroup
For $u\in\cR_i$, recall the notation
\[
(r_{-i},u)=(r_1,\ldots,r_{i-1},u,r_{i+1},\ldots,r_n),
\]
and define
\[
F\bigl((r_{-i},u),\vartheta\bigr)
=\sum_{j\ne i}\left[
\E_{z_j\sim r_j}\log p_\vartheta(x_j,z_j)+H(r_j)
\right]
+\E_{z_i\sim u}\log p_\vartheta(x_i,z_i)+H(u).
\]
\egroup
For a selected observation $i$, we update its latent distribution by solving
\begin{equation}
u^\star\in\argmaxx_{u\in\cR_i}
\sup_{\vartheta\in\Theta}F\bigl((r_{-i},u),\vartheta\bigr).
\label{eq:row-profile}
\end{equation}
We call this a ``profiled latent distribution update'' because the parameter
$\theta$ is optimized out before the latent distribution is selected.
Having selected $u^\star$, choose a parameter value that maximizes the free
energy for this choice:
\begin{equation}
\theta^+\in\argmaxx_{\vartheta\in\Theta}
F\bigl((r_{-i},u^\star),\vartheta\bigr),
\label{eq:parameter-selector}
\end{equation}
and perform an ordinary E-step at that parameter:
\begin{equation}
r_j^+(z_j)=p_{\theta^+}(z_j\mid x_j),
\qquad j=1,\ldots,n.
\label{eq:exact-posterior-refresh}
\end{equation}
The refresh step in Equation \eqref{eq:exact-posterior-refresh} does not change $\theta^+$ or $\ellobs(\theta^+)$. It replaces
the proposed latent distributions by the exact posterior and closes the remaining
KL gap by raising the free energy to $\ellobs(\theta^+)$. Thus, the other latent
distributions are held fixed only during the search and 
then can all change in the final E-step.

For the exact update, we assume that the parameter suprema are finite and
attained and that a maximizing latent distribution exists.
The same
likelihood-ascent argument applies if $u^\star$ in
\eqref{eq:row-profile} is replaced by any latent distribution $\tilde u$
satisfying
\[
\sup_{\vartheta\in\Theta}F\bigl((r_{-i},\tilde u),\vartheta\bigr) \geq \sup_{\vartheta\in\Theta}F\bigl((r_{-i},r_i),\vartheta\bigr).
\]
Thus a global maximizer over $u$ is not required for ascent.

The key step, the profiled latent distribution update in Equation \eqref{eq:row-profile}, is inspired by Hartigan's $k$-means algorithm: it is a ``soft-assignment'' greedy update with respect to the profiled free energy which is analogous to Hartigan's greedy update with respect to the SSE (see Remark~\ref{rem:hartigan-greedy}).

\paragraph{Algorithm.}
Our approach is introduced as pseudo-code in Algorithm~\ref{alg:hem-update}.  In the particular case of a Gaussian mixture, we further provide efficient procedures for the first step of Algorithm~\ref{alg:hem-update} in Section~\ref{sec:gaussian-analysis}. For that step, as the profiled likelihood is a difference of concave functions, a convex-concave approach is put forward and is the content of  Algorithm~\ref{alg:gaussian-hem}.

The second step of Algorithm~\ref{alg:hem-update} is the classical M-step of the EM and usually a simple parameter refit.

In practice, we suggest performing an H-EM step on the observation that yields the greatest improvement in the lower bound after the classical EM algorithm has stalled. One can very well introduce H-EM steps within the EM algorithm or perform a sequence of H-EM steps only.

\begin{algorithm}[H]
\caption{One exact Hartigan--EM update}
\label{alg:hem-update}
\begin{algorithmic}[1]
\Require Current parameter $\theta$, posterior distributions
         $r_j=p_\theta(\cdot\mid x_j)$, and an observation index $i$.
\State Keeping $r_{-i}$ fixed, choose
\[
  u^\star\in\argmaxx_{u\in\cR_i}
  \sup_{\vartheta\in\Theta}F((r_{-i},u),\vartheta).
\]
\State Take the parameter refit associated with $u^\star$,
\[
  \theta^+\in\argmaxx_{\vartheta\in\Theta}
  F((r_{-i},u^\star),\vartheta).
\]
\State Set $r_j^+=p_{\theta^+}(\cdot\mid x_j)$ for every $j\in[n]$.
\State \Return $(r^+,\theta^+)$.
\end{algorithmic}
\end{algorithm}

In the next section we compare H-EM to classic EM and show precisely how and when the proposed approach improves on the EM updates.

\subsection{Comparison with an ordinary EM update}
\label{sec:profiles}

Suppose an E-step has just been performed at the current parameter $\theta$. Thus, $r_j(z_j)=p_\theta(z_j\mid x_j)$ for every observation $j$, and
\[
F(r,\theta)=\ellobs(\theta).
\]
For comparison, an ordinary M-step would keep these latent distributions
fixed and choose
\begin{equation}
\theta_{\mathrm{EM}}\in
\argmaxx_{\vartheta\in\Theta}F(r,\vartheta).
\label{eq:ordinary-em-comparison}
\end{equation}
The following proposition compares this M-step with our profiled
latent distribution update, starting from the same latent distributions.

\begin{proposition}[Improvement over the EM lower bound]
\label{prop:em-bound-comparison}
Suppose an exact E-step has been performed at $\theta$, so that
$r_j(z_j)=p_\theta(z_j\mid x_j)$ for every $j$, as in
\eqref{eq:posterior-map}. 
Then
\begin{equation}
\begin{aligned}
\ellobs(\theta^+)-\ellobs(\theta)
\ge F\bigl((r_{-i},u^\star),\theta^+\bigr)-F(r,\theta)
\ge F(r,\theta_{\mathrm{EM}})-F(r,\theta)
\ge 0.
\end{aligned}
\label{eq:exact-row-chain}
\end{equation}
In particular, the observed likelihood increases strictly whenever the selected latent distribution and parameter give a value of $F$ strictly above $F(r,\theta)$.
\end{proposition}

\begin{proof}
The first inequality follows from the free-energy bound and $F(r,\theta)=\ellobs(\theta)$. The second holds because the H-EM search includes $u=r_i$, which recovers the ordinary M-step. The last follows because the M-step can retain the current parameter.
\end{proof}

We note that this result compares the optimized lower bounds and does not imply $\ellobs(\theta^+)\ge\ellobs(\theta_{\mathrm{EM}})$. The two bounds may have different gaps to the observed likelihood at their respective new parameters. 
Lemma~\ref{lem:free-energy-identity} hints at where the ELBO gain may materialize in the observed likelihood. We revisit this question in Section~\ref{sec:exponential-family-gain}.

As said before, a numerical search need not find the global maximum in \eqref{eq:row-profile} to preserve ascent.  A proposed latent distribution $u$ and parameter $\widetilde\theta$ suffice if
\begin{equation}
F\bigl((r_{-i},u),\widetilde\theta\bigr)\ge F(r,\theta).
\label{eq:weak-ascent-test}
\end{equation}
The same free-energy bound then proves likelihood ascent.    If we also want the numerical update to achieve an ELBO at least
as large as that obtained by an ordinary M-step from the same
latent distributions $r$, we require the stronger acceptance condition
\[
F\bigl((r_{-i},u),\widetilde\theta\bigr)
\ge F(r,\theta_{\mathrm{EM}}),
\]
where $\theta_{\mathrm{EM}}$ is defined in
\eqref{eq:ordinary-em-comparison}. This preserves the full chain
of inequalities in \eqref{eq:exact-row-chain}, with $u$ and
$\widetilde\theta$ replacing $u^\star$ and $\theta^+$, even if
the latent distribution search and the parameter refit are approximate.

\subsection{When EM has reached a fixed point}
\label{sec:terminality}

In this section we show that the set of exact H-EM fixed points is included in the set of exact EM
fixed points and that the exclusion can be strict.

We call $(r,\theta)$ an \emph{exact EM fixed point} if $r$ is the posterior
at $\theta$ and the current parameter $\theta$ maximizes the free energy with
$r$ fixed. In both algorithms we retain current values when they are
among the maximizers.

\begin{proposition}[Stopping condition for exact H-EM]
\label{prop:escape-em-fixed-point}
Suppose $r$ is the posterior at $\theta$. Then $(r,\theta)$ is fixed
under every exact H-EM update if and only if
\begin{equation}
\sup_{\vartheta\in\Theta}F\bigl((r_{-i},u),\vartheta\bigr)\le F(r,\theta)
\quad\text{for every }i\text{ and }u\in\cR_i.
\label{eq:hem-terminal}
\end{equation}
If the inequality fails for observation $i$, the exact update at $i$
strictly increases the observed likelihood.
\end{proposition}

\begin{proof}
Under \eqref{eq:hem-terminal}, $(r_i,\theta)$ is optimal for every $i$
and the tie rule leaves the state fixed. Taking $u=r_i$ recovers the
ordinary M-step, so $\theta$ already maximizes $F(r,\cdot)$. If the
inequality fails, strict ascent follows from \eqref{eq:exact-row-chain}.
\end{proof}

It is easy to find an example where the inclusion of fixed points is strict. Take the observations $-a$ and $a$ in an equal-weight, symmetric two-component
Gaussian mixture with known variance $\sigma^2$. The means $(0,0)$
give an EM fixed point with equal responsibilities. Assigning $a$
entirely to the first component and refitting gives means $(a/3,-a)$
and an ELBO gain of $a^2/(3\sigma^2)-\log 2$, which is positive for
$a^2>3\sigma^2\log 2$.

For repeated exact H-EM updates, \cref{app:general-proofs} gives
conditions under which every accumulation point satisfies
\eqref{eq:hem-terminal}.

\subsection{The gain in exponential-family models}
\label{sec:exponential-family-gain}

We compute the change in observed log-likelihood from an H-EM update at
an EM fixed point and relate it to the ELBO gain used to choose the update.
Moving the parameter from an EM fixed point with the latent distributions
held fixed has an ELBO cost. H-EM can improve the ELBO if updating one
latent distribution at the new parameter recovers more than this cost.

In natural parameters, the free energy takes the form
\begin{equation}
F(r,\vartheta)=\langle T(r),\vartheta\rangle-A_r(\vartheta)+C(r),
\label{eq:freeenergyform}
\end{equation}
where $T(r)$ collects the expected sufficient statistics and $A_r$ is a
differentiable convex sum of log-partition terms on the open convex
parameter domain $\Theta$. We write
\[
D_A(a,b)=A(a)-A(b)-\langle\nabla A(b),a-b\rangle
\]
for the Bregman
divergence corresponding to $A$ \citep{banerjee2005bregman}.

\begin{proposition}[Exact gain at an EM fixed point]
\label{prop:exponential-family-gain}
At an EM fixed point $(r,\theta)$, consider a proposed parameter
$\theta^+\in\Theta$ and write $r_j^+=p_{\theta^+}(\cdot\mid x_j)$.
Whenever the displayed quantities are finite,
\begin{align}
F((r_{-i},r_i^+),\theta^+)-F(r,\theta)
&=\KL(r_i\|r_i^+)-D_{A_r}(\theta^+,\theta),\label{eq:one-posterior-gain}\\
\ellobs(\theta^+)-\ellobs(\theta)
&=\sum_{j=1}^n\KL(r_j\|r_j^+)-D_{A_r}(\theta^+,\theta).
\label{eq:exponential-family-gain}
\end{align}
For an exact H-EM update at $i$, the first line gives the ELBO gain before
the final E-step. The difference between the two lines is the gain from
refreshing the remaining latent distributions.
\end{proposition}

\begin{proof}
Since $\theta$ maximizes $F(r,\cdot)$, we have $T(r)=\nabla A_r(\theta)$.
Thus \eqref{eq:freeenergyform} gives the loss at fixed $r$ as
$F(r,\theta)-F(r,\theta^+)=D_{A_r}(\theta^+,\theta)$.

By \eqref{eq:free-energy-identity}, updating $r_i$ at $\theta^+$ adds
$\KL(r_i\|r_i^+)$ to the ELBO. Updating all posteriors adds their sum
and gives $\ellobs(\theta^+)$. This proves both identities since
$F(r,\theta)=\ellobs(\theta)$. Joint maximization in exact H-EM selects
$r_i^+$ at the refitted parameter.
\end{proof}

For a mixture of regular exponential-family component densities
$g_{\theta_k}$ with fixed mixing weights, the loss with the old
responsibilities held fixed is
\begin{equation}
D_{A_r}(\theta^+,\theta)
=\sum_k R_k\KL\bigl(g_{\theta_k}\|g_{\theta_k^+}\bigr),
\qquad R_k=\sum_{j=1}^n r_{jk}.
\label{eq:mixture-information-gain}
\end{equation}

Starting from any current posterior, the ELBO gain from changing one
latent distribution and refitting exactly is given in
\cref{app:refit-gain}.

\subsection{Relation to the AECM algorithm}
\label{sec:aecm-relation}

Ordinary EM augments the observed data $x$ with the latent variables
$z$. The alternating expectation--conditional maximization (AECM)
framework allows the augmentation to vary from one E-step to the next
\citep{meng1997aecm,vandyk2010cross}. For a selected observation $i$,
an exact H-EM update is an EM update with augmented
data $(x,z_{-i})$.  The observation $x_i$ remains in the likelihood,
and its latent variable $z_i$ is integrated out. To see this, we
reverse the order of maximization in our first step of the H-EM algorithm and, thus, first optimize the distribution
of $z_i$ for each candidate parameter $\vartheta$.

\begin{proposition}[Integrating out one latent variable]
\label{prop:collapsed-row}
Fix $r_{-i}$.  Under the assumptions of \cref{sec:neal-hinton}, the following
identities hold for every $\vartheta\in\Theta$ whenever the displayed
quantities are finite:
\begin{align}
\sup_{u\in\cR_i}F((r_{-i},u),\vartheta)
&=\ellobs(\vartheta)
-\sum_{j\ne i}\KL\!\left(r_j\,\middle\|\,p_\vartheta(z_j\mid x_j)\right)
\label{eq:deleted-kl}\\
&=\log f_\vartheta(x_i)
+\sum_{j\ne i}\left[\E_{r_j}\log p_\vartheta(x_j,z_j)+H(r_j)\right].
\label{eq:reduced-auxiliary}
\end{align}
If $r$ is the posterior at the current parameter $\theta$ and the finite global maxima are attained, exact H-EM and EM with $z_i$ integrated out have the same set of possible parameter updates.
\end{proposition}

\begin{proof}
In \eqref{eq:free-energy-identity}, maximizing over $u$ sets the $i$th KL term to zero by taking $u=p_\vartheta(z_i\mid x_i)$. This proves the first equality; expanding the remaining terms gives the second.

When $r$ is the current posterior, the second expression is, up to an entropy term independent of $\vartheta$, the EM auxiliary function for the augmented density
\begin{equation}
p_\vartheta(x,z_{-i})
=f_\vartheta(x_i)\prod_{j\ne i}p_\vartheta(x_j,z_j).
\label{eq:reduced-augmentation-density}
\end{equation}
Finally,
\begin{equation}
\sup_{u\in\cR_i}\sup_{\vartheta\in\Theta}F((r_{-i},u),\vartheta)
=\sup_{\vartheta\in\Theta}\sup_{u\in\cR_i}F((r_{-i},u),\vartheta),
\label{eq:aecm-hem-elimination-orders}
\end{equation}
since both sides optimize over $\cR_i\times\Theta$.  When the maxima are
attained, either order yields the same set of parameter components of the
joint maximizers.
\end{proof}

Thus, optimizing the selected observation's latent distribution removes the
$i$th KL term in \eqref{eq:deleted-kl}, while its observed-likelihood
contribution $\log f_\vartheta(x_i)$ remains.
Refreshing the posterior before selecting another
observation therefore gives an observation-wise instance of alternating
expectation--conditional maximization (AECM)
\citep{meng1997aecm,vandyk2010cross}.

H-EM is thus a practically appealing way of carrying out this particular version of AECM. Indeed,  the advantage of profiling the parameter $\vartheta$ first is that an explicit
refit reduces the joint optimization to a search over one latent distribution.  In
a $K$-component mixture, this is a $(K-1)$-dimensional simplex.  

\begin{remark}[A proximal interpretation]
With $r$ fixed at the current posterior, the ordinary M-step maximizes
\[
\ellobs(\vartheta)
-\sum_j\KL\!\left(r_j\,\middle\|\,p_\vartheta(z_j\mid x_j)\right).
\]
Thus EM is a proximal step: it maximizes the observed log-likelihood
while penalizing changes in the posterior distributions
\citep{chretien2008em}. As \eqref{eq:deleted-kl} shows, optimizing
the selected latent distribution removes precisely its KL penalty.
Under exact optimization, H-EM therefore retains the penalties
for all other observations while allowing the selected posterior
to change without its own penalty. This relaxation can permit
an improving update even at an EM fixed point.
\end{remark}

\section{The case of Gaussian mixture model}
\label{sec:gaussian-analysis}

We now specialize H-EM to a Gaussian mixture model. In this setting, the means
can be profiled out explicitly, giving an objective that depends only
on the responsibilities. We use this objective to update one observation
at a time. The profiling and small-variance proofs are in
\cref{app:gaussian-proofs}.

Consider a $K$-component Gaussian mixture with fixed weights
$\pi_k>0$, a known common covariance $\sigma^2I_d$, and unknown means
$\mu_1,\ldots,\mu_K$. Here $K\ge2$, $\sum_k\pi_k=1$, and
$\sigma^2>0$. Write $r_{ik}=r_i(z_i=k)$ and use the convention
$0\log0=0$. The posterior responsibilities at means $\mu$ are
\begin{equation}
r_{ik}(\mu)
=\frac{\pi_k\exp\{-\|x_i-\mu_k\|^2/(2\sigma^2)\}}
{\sum_{\ell=1}^K\pi_\ell
 \exp\{-\|x_i-\mu_\ell\|^2/(2\sigma^2)\}},
\label{eq:gaussian-posterior}
\end{equation}
while the observed-data density is
\begin{equation}
f_\mu(x_i)=\sum_{k=1}^K\pi_k(2\pi\sigma^2)^{-d/2}
\exp\!\left\{-\frac{\|x_i-\mu_k\|^2}{2\sigma^2}\right\}.
\label{eq:gaussian-observed-density}
\end{equation}
The observed log-likelihood is therefore
\begin{equation}
\ellobs(\mu)=\sum_{i=1}^n\log f_\mu(x_i).
\label{eq:gaussian-observed-likelihood}
\end{equation}

To construct the profiled update, we first maximize the ELBO over the
means for a fixed responsibility matrix $r$.
For each component, define its total responsibility and weighted sum by
\begin{equation}
R_k=\sum_jr_{jk},\qquad m_k=\sum_jr_{jk}x_j.
\label{eq:gaussian-statistics}
\end{equation}
We call $R_k$ the \emph{component mass}, which is the soft analogue of the number
of observations assigned to component $k$.
The following lemma gives the fitted means and the resulting profiled ELBO.

\begin{lemma}[Profiling the Gaussian means]
\label{lem:gaussian-profile}
Let $r$ be a responsibility matrix with $R_k>0$ for every component.
Then $F(r,\mu)$ is uniquely maximized over the means by
\begin{equation}
\widehat\mu_k(r)=\frac{m_k}{R_k},\qquad k=1,\ldots,K,
\label{eq:gaussian-mean-profile}
\end{equation}
and the profiled ELBO is
\begin{equation}
\begin{aligned}
\sup_\mu F(r,\mu)
=-\frac{nd}{2}\log(2\pi\sigma^2)
-\frac{1}{2\sigma^2}\sum_i\|x_i\|^2
+\sum_iH(r_i)+\sum_{i,k}r_{ik}\log\pi_k
+\frac{1}{2\sigma^2}\sum_k\frac{\|m_k\|^2}{R_k}.
\end{aligned}
\label{eq:gaussian-profile}
\end{equation}
\end{lemma}

The proof is given in \cref{app:gaussian-mean-profile}. This expression
allows us to evaluate a change in responsibilities after refitting
all means. We next specialize it to one observation's responsibility vector.

\subsection{Refitting after changing one responsibility}

To update observation $i$, subtract its current contribution from each
component:
\begin{equation}
A_{ik}=R_k-r_{ik},\qquad a_{ik}=m_k-r_{ik}x_i.
\label{eq:soft-loo-statistics}
\end{equation}
Thus, $A_{ik}$ is the total responsibility assigned to component $k$ by all
observations other than $i$, and $a_{ik}$ is their responsibility-weighted
sum.
Assume $A_{ik}>0$ and write
\begin{equation}
\nu_{ik}=\frac{a_{ik}}{A_{ik}}.
\label{eq:soft-loo-means}
\end{equation}
For this fixed $i$, we also write $A_k=A_{ik}$, $a_k=a_{ik}$,
and $\nu_k=\nu_{ik}$. The new responsibility vector $u$ lies in $\simplex_K$.
Let $e_k\in\R^K$ denote the $k$th standard basis vector. It corresponds to
assigning observation $i$ entirely to component $k$. The vectors
$e_1,\ldots,e_K$ are the vertices of $\simplex_K$.

\begin{proposition}[The Gaussian responsibility update]
\label{thm:gaussian-row}
There is a constant $C_i(r_{-i})$, independent of $u$, such that
\begin{equation}
\sup_\mu F((r_{-i},u),\mu)=C_i(r_{-i})+g_i(u),
\label{eq:gaussian-row-profile-relation}
\end{equation}
where
\begin{equation}
\label{eq:gaussian-row}
g_i(u)=H(u)+\sum_ku_k\log\pi_k
-\frac{1}{2\sigma^2}\sum_k
\frac{A_ku_k}{A_k+u_k}\lVert x_i-\nu_k\rVert^2.
\end{equation}
The corresponding fitted means are
\begin{equation}
\mu_k^+(u)=\frac{A_k\nu_k+u_kx_i}{A_k+u_k}.
\label{eq:gaussian-row-means}
\end{equation}
\end{proposition}

The proof, which uses a weighted sum-of-squares identity, is given in
\cref{app:gaussian-mean-profile}.  For comparison, an ordinary E-step computes the responsibilities based on the distances
to fixed means. Here, however,  the factor $A_ku_k/(A_k+u_k)$ accounts for
the displacement of the means when $r_i$ is replaced by $u$.
Further, observe that the distance term
\begin{equation}
D_i(u):=\sum_k\frac{A_ku_k}{A_k+u_k}\lVert x_i-\nu_k\rVert^2
\label{eq:distance-functional}
\end{equation}
is concave. Thus, $g_i$ is a difference of concave functions and, in general, not concave. It is
continuous on the simplex, so a maximizer exists.  At positive
variance, every maximizer is in the interior of the simplex: moving a small amount of
mass into a zero coordinate increases the entropy by more than
it changes the other terms. Details are in
\cref{app:gaussian-curvature}.

\subsection{When an EM fixed point is also an H-EM fixed point}
\label{sec:gaussian-concavity}

We give a sufficient condition for a given EM
fixed point to remain fixed under exact H-EM. In \eqref{eq:gaussian-row},
the entropy term contributes negative curvature to $g_i$, while refitting
the means contributes positive curvature. When the fitted component
masses are sufficiently large relative to the sample diameter at the
given variance, the entropy term dominates and $g_i$ is strictly concave.

\begin{proposition}[A sufficient condition for no improvement from a single-observation update]
\label{prop:gaussian-diameter}
Let $(r,\widehat\mu)$ be an exact EM fixed point with
$R_k\ge cn$ for every $k$, where $c>0$ and $cn>1$. If the sample
diameter $D_n=\max_{a,b}\|x_a-x_b\|$ satisfies
\begin{equation}
D_n^2<2\sigma^2(cn-1),
\label{eq:gaussian-diameter-condition}
\end{equation}
then each $g_i$ is strictly concave on $\simplex_K$, with $r_i$ as its unique
maximizer.  Hence no change of a single responsibility can
strictly improve the profiled ELBO, and the exact H-EM update
leaves the fitted means unchanged.
\end{proposition}

\begin{proof}
On the interior of the simplex, the Hessian is diagonal, with
\[
\frac{\partial^2g_i}{\partial u_k^2}
=-\frac1{u_k}
+\frac{A_{ik}^2\lVert x_i-\nu_{ik}\rVert^2}
{\sigma^2(A_{ik}+u_k)^3}.
\]
Since $\nu_{ik}$ is a convex combination of the other observations,
$\lVert x_i-\nu_{ik}\rVert^2\le D_n^2$ and $A_{ik}\ge cn-1$.
For every tangent direction $v$ with $\sum_kv_k=0$,
Cauchy--Schwarz and the equality of its positive and negative
coordinate sums give
\[
\sum_k\frac{v_k^2}{u_k}\ge\|v\|_1^2\ge2\|v\|_2^2.
\]
Consequently,
\[
v^\top\nabla^2g_i(u)v
\le\left(-2+\frac{D_n^2}{\sigma^2(cn-1)}\right)\|v\|_2^2.
\]
The same argument on every face, together with continuity at
the boundary, proves strict concavity. At an EM fixed point,
the positive posterior responsibility vector $r_i$ is a stationary point
of $g_i$ under the simplex constraint. It is therefore the unique maximizer, and its
mean refit is again $\widehat\mu$.
\end{proof}

\begin{remark}[Sample size, dimension, and component masses]
\bgroup
Consider a sequence of mixture problems indexed by $n\to\infty$. Allow the
dimension $d_n$, noise level $\sigma_n$, and component means
$\mu_{1,n}^\star,\ldots,\mu_{K_n,n}^\star$ to vary with $n$. For
$i=1,\ldots,n$, let
\[
X_{i,n}=\mu_{Z_{i,n},n}^\star+\sigma_n\varepsilon_{i,n},
\qquad
\varepsilon_{i,n}\sim N(0,I_{d_n}),
\]
with independent noise vectors, and define
\[
\Delta_n=\max_{k,\ell\le K_n}
\|\mu_{k,n}^\star-\mu_{\ell,n}^\star\|,
\qquad
D_n=\max_{a,b\le n}\|X_{a,n}-X_{b,n}\|.
\]
Conditionally on the labels, Gaussian norm concentration gives
\[
\frac{D_n^2}{\sigma_n^2}
=O_p\!\left(d_n+\log n+\frac{\Delta_n^2}{\sigma_n^2}\right).
\]
First, suppose that $K_n\equiv K$ and $c>0$ are fixed. The diameter condition
then holds with probability tending to one if
\[
\frac{d_n+\log n+\Delta_n^2/\sigma_n^2}{n}\longrightarrow0.
\]
Writing $R_{k,n}$ for the fitted mass of component $k$ in the $n$th problem,
the conclusion is uniform over EM fixed points with $R_{k,n}\ge cn$.
If instead $K_n$ may grow and $R_{k,n}\ge\alpha n/K_n$ for a fixed
$\alpha>0$, the corresponding sufficient condition is
\[
\frac{K_n(d_n+\log n+\Delta_n^2/\sigma_n^2)}{n}\longrightarrow0.
\]
\egroup
The relevant scale is therefore the ratio of dimension to component
size.  
\end{remark}
\begin{remark}[Reverting the condition]
    At an exact EM fixed point, write $R_{\min}=\min_k R_k$ and suppose
$R_{\min}>1$. Taking $c=R_{\min}/n$ in
Proposition~\ref{prop:gaussian-diameter} shows that
\[
  D_n^2<2\sigma^2(R_{\min}-1)
  \quad\Longrightarrow\quad
  r_i \text{ is the unique maximizer of } g_i
  \text{ for every }i.
\]
Consequently, a strict improvement from a single-observation H-EM
update requires 
\[
D_n^2\ge 2\sigma^2(R_{\min}-1).
\]
\end{remark}

\subsection{The small-variance limit and Hartigan's algorithm}
\label{sec:hard-limit}
Here and below, ``hard'' means that every responsibility vector is a standard
basis vector, so each observation is assigned entirely to one component.
Under the initialization and uniqueness assumptions below, as the variance vanishes, the
selected responsibility vector converges to the vertex for Hartigan's
best destination, the refitted means converge to the corresponding
centroids, and the final E-step becomes one Lloyd reassignment.

For a hard partition $P=(C_1,\ldots,C_K)$, let $i\in C_c$ and remove
observation $i$ without emptying its source cell. Define the leave-one-out
masses and centroids by
\begin{equation}
A_k=|C_k|-\mathbf 1\{k=c\},
\qquad
\nu_k=\frac{1}{A_k}\sum_{j\in C_k,\,j\ne i}x_j,
\label{eq:hard-loo-statistics}
\end{equation}
and the corresponding insertion costs by
\begin{equation}
d_k=\frac{A_k}{A_k+1}\|x_i-\nu_k\|^2.
\label{eq:insertion-cost-prelim}
\end{equation}
This is the increase in squared error after inserting $x_i$ into cell $k$
and refitting its centroid, by the identity in \cref{app:gaussian-mean-profile}.
At a simplex vertex,
\begin{equation}
D_i(e_k)=\frac{A_k}{A_k+1}\lVert x_i-\nu_k\rVert^2=d_k.
\label{eq:vertex-hartigan}
\end{equation}
Thus the vertices correspond exactly to Hartigan's possible
destinations. We first keep these leave-one-out quantities fixed.

\begin{proposition}[Convergence to the best hard relocation]
\label{thm:row-hardening}
Suppose $A_k>0$ for every $k$ and that $d_h<d_k$ for every $k\ne h$.
Write
\begin{equation}
\delta_H=\min_{k\ne h}(d_k-d_h)>0,\qquad
\pi_{\max}=\max_k\pi_k,\qquad
C_\pi=\log K+\log\frac{\pi_{\max}}{\pi_h}.
\label{eq:hartigan-gap}
\end{equation}
Every maximizer $u^\sigma$ of $g_i$ satisfies
\begin{equation}
1-u_h^\sigma\le\frac{2\sigma^2C_\pi}{\delta_H},
\label{eq:row-hardening-bound}
\end{equation}
and hence $u^\sigma\to e_h$ as $\sigma^2\downarrow0$.
\end{proposition}

\begin{proof}
Concavity of $D_i$ gives
$D_i(u)\ge\sum_ku_kd_k\ge d_h+\delta_H(1-u_h)$.
The vector $e_h$ assigns $x_i$ entirely to cluster $h$, so
$H(e_h)=0$ and $D_i(e_h)=d_h$. Since $u^\sigma$ maximizes $g_i$,
\[
g_i(u^\sigma)\ge g_i(e_h)
=\log\pi_h-\frac{d_h}{2\sigma^2}.
\]
Substituting the expression for $g_i(u^\sigma)$ and rearranging gives
\[
D_i(u^\sigma)-d_h
\le 2\sigma^2\left[
H(u^\sigma)+\sum_k u_k^\sigma\log\pi_k-\log\pi_h
\right]
\le 2\sigma^2 C_\pi,
\]
where the last inequality uses $H(u^\sigma)\le\log K$ and
$\sum_k u_k^\sigma\log\pi_k\le\log\pi_{\max}$.
Combining these inequalities proves the claim.
\end{proof}

H-EM also recomputes all posterior responsibilities after the mean refit.
When the nearest centroids at the limiting means are unique, the final
E-step converges to a simultaneous nearest-centroid reassignment.
This reassignment preserves a strict decrease obtained by the relocation.

\begin{proposition}[A strict relocation survives reassignment]
\label{thm:hartigan-lloyd-escape}
Let $P'=P^{i\to h}$ be a relocation with $d_h<d_c$, where $c$
is the current cell of $i$, and suppose it does not empty $c$.
\bgroup
Let $Q$ be the Lloyd-updated partition obtained
from $P'$ by the rule in \eqref{eq:lloyd-map}, retaining the labels of
$P'$ in ties. In the notation of that equation,
\begin{equation}
Q=(C_1^+,\ldots,C_K^+).
\label{eq:hartigan-then-lloyd}
\end{equation}
Then,
\egroup
\begin{equation}
\SSE(Q)<\SSE(P).
\label{eq:strict-hard-escape}
\end{equation}
The observation $i$ cannot return to $c$.  If $h$ is the unique
best insertion, it remains in $h$.  If a label becomes unused in $Q$, then
$\SSE(Q)$ denotes the sum of squared errors over the remaining nonempty cells.
\end{proposition}

\begin{proof}
The relocation gives $\SSE(P')<\SSE(P)$. Nearest-centroid
assignment and subsequent refitting cannot increase squared
error, so $\SSE(Q)\le\SSE(P')<\SSE(P)$.
Write $\alpha_k=A_k/(A_k+1)$ and $\mu_k'=\mu_k(P')$. Only cell $h$
receives $x_i$, so $x_i-\mu_h'=\alpha_h(x_i-\nu_h)$ and
$\mu_k'=\nu_k$ for $k\ne h$. Therefore
\begin{equation}
\|x_i-\mu_h'\|^2=\alpha_hd_h,\qquad
\|x_i-\mu_k'\|^2=d_k/\alpha_k\quad(k\ne h).
\label{eq:postmove-distances}
\end{equation}
Since $0<\alpha_k<1$ and $d_h<d_c$, the new mean in cell $h$
is strictly closer than the mean in $c$. The same comparison
holds against every other cell when $h$ uniquely minimizes $d_k$.
\end{proof}

\bgroup
Let $P'=P^{i\to h}$ be the unique best Hartigan relocation and $Q$ the
Lloyd-updated partition obtained from $P'$ by \eqref{eq:lloyd-map}.
With the uniqueness and initialization assumptions in
\cref{prop:completed-hard-limit}, the limiting update is
\begin{equation}
P\longmapsto P'\longmapsto Q.
\label{eq:discrete-hard-map}
\end{equation}
\egroup
The Lloyd reassignment can move observations other than $i$. A strict
relocation decreases the squared error of a Lloyd fixed partition, and
the reassignment preserves that decrease.

\begin{proposition}[Small-variance limit of an H-EM update]
\label{prop:completed-hard-limit}
Let $P$ be a partition and choose an observation $i$ whose
removal leaves every cell nonempty. Suppose its best Hartigan
destination $h$ is unique, and write $P'=P^{i\to h}$. Let $Q$ be the
Lloyd-updated partition obtained from $P'$ by \eqref{eq:lloyd-map}.
Assume each observation is uniquely nearest to its own centroid
in $P$ and has a unique nearest centroid in $P'$.

Starting from means $\theta$ and their posterior responsibilities,
perform an exact H-EM update at $i$. Denote the selected responsibility
vector by $u$,
the refitted means by $\theta^+$, and the refreshed responsibilities
by $r^+$, suppressing their dependence on $\sigma$.
If $\theta\to\mu(P)$ as $\sigma^2\downarrow0$, then
\begin{equation}
u\to e_h,
\qquad \theta^+\to\mu(P'),
\qquad r^+\to\mathbf{1}_Q.
\label{eq:completed-hard-limit}
\end{equation}
Here $\mathbf{1}_Q$ is the hard responsibility matrix of $Q$.
If $h$ differs from the current label of $i$, then
$Q\ne P$ and $\SSE(Q)<\SSE(P)$.
\end{proposition}

The proof is in \cref{app:completed-limit}.

\subsection{A monotone iteration to update one responsibility vector}
\label{sec:algorithm}
Recall that we aim to maximize $g_i$ in \eqref{eq:gaussian-row}, with the other
responsibilities held fixed. As noted above, this is a difference of concave
functions. The classical way to approach such a problem is to replace the
nonlinear concave distance term by a local linear approximation and maximize
the resulting lower bound. This approach is coined concave-convex procedure (CCCP) \cite{yuille2003concave}.

Here we replace the concave distance term
\[
\sum_k\frac{A_ku_k}{A_k+u_k}\lVert x_i-\nu_k\rVert^2
\]
by its tangent at a current iterate $u^{(t)}$.  After omitting an additive
constant independent of $u$, the lower bound is
\begin{equation}
u\longmapsto
\sum_k u_k\log\left(\frac{\pi_k}{u_k}\right)
-\frac{1}{2\sigma^2}\sum_k
u_k\left(\frac{A_k}{A_k+u_k^{(t)}}\right)^2\lVert x_i-\nu_k\rVert^2.
\label{eq:gaussian-tangent-bound}
\end{equation}
After a simple rewriting, this is a Kullback--Leibler projection problem. Thus,
setting
\begin{equation}
c_{ik}^{(t)}=
\left(\frac{A_k}{A_k+u_k^{(t)}}\right)^2
\frac{\lVert x_i-\nu_k\rVert^2}{2\sigma^2},
\qquad
u_k^{(t+1)}=
\frac{\pi_k e^{-c_{ik}^{(t)}}}
{\sum_{\ell=1}^K\pi_\ell e^{-c_{i\ell}^{(t)}}},
\label{eq:gaussian-local-update}
\end{equation}
gives an explicit monotone iteration. The tangent bound, with its constant restored, agrees with $g_i$ at $u^{(t)}$. Maximizing it therefore gives $g_i(u^{(t+1)})\ge g_i(u^{(t)})$.

At an EM fixed point, starting this iteration from $r_i$ returns $r_i$. To find an improvement, one must therefore start elsewhere. A natural choice is
\[
k^\star\in\argmaxx_{k\in[K]}g_i(e_k),
\qquad u^{(0)}=e_{k^\star}.
\]
Other vertices can also be considered in the algorithm. We retain the current responsibility vector
among the candidates and select the one with the largest value of $g_i$.

\begin{algorithm}[H]
\caption{One Gaussian H-EM update with iterative refinement}
\label{alg:gaussian-hem}
\begin{algorithmic}[1]
\Require Current means $\mu$, posterior responsibilities $r$, and observation $i$
\State Compute the leave-one-out masses $A_k$.
\If{any $A_k\le0$}
  \State \Return $(r,\mu)$
\EndIf
\State Compute the leave-one-out means $\nu_k$ and the squared distances $\lVert x_i-\nu_k\rVert^2$.
\State Initialize the candidate set with $r_i$ and the best vertex $e_{k^\star}$.
\State Apply \eqref{eq:gaussian-local-update} from $e_{k^\star}$ and any other chosen starts; add the resulting vectors to the candidate set.
\State Choose a candidate $u$ maximizing $g_i$, retaining $r_i$ on ties.
\State Refit the means: $\widetilde\mu_k\gets(A_k\nu_k+u_kx_i)/(A_k+u_k)$.
\If{$F((r_{-i},u),\widetilde\mu)\ge F(r,\mu)$}
  \State Recompute all responsibilities using \eqref{eq:gaussian-posterior} at $\widetilde\mu$.
  \State \Return the new responsibilities and $\widetilde\mu$.
\Else
  \State \Return $(r,\mu)$
\EndIf
\end{algorithmic}
\end{algorithm}

Since $r_i$ remains a candidate, the selected value of $g_i$ is at least
$g_i(r_i)$.  The corresponding refit therefore satisfies the acceptance
inequality.  Checking it explicitly protects against
numerical error.  By \eqref{eq:weak-ascent-test}, every accepted update yields
a nondecrease in the observed likelihood.  The local search need not find a
global maximizer, and failure to find an improvement does not establish the
stopping condition in \eqref{eq:hem-terminal}.

The stall-and-rescue strategy described in \cref{sec:analysis} avoids
recomputing all responsibilities after every observation in a full pass.
Computing the component totals $R_k$ and $m_k$ for all $k$ costs $O(nKd)$.
For a given observation, forming the required distances costs $O(Kd)$, and
each iteration of \eqref{eq:gaussian-local-update} then costs $O(K)$.

The numerical results below apply the monotone iteration in
\eqref{eq:gaussian-local-update} after EM has
converged and compare it with independent grid searches, hard refits, and
random EM restarts. Search settings and stopping rules are given in
\cref{app:rescue-implementation}.

\section{Numerical results}
\label{sec:numerical}

In this section, we study when H-EM can improve a converged EM fit and what
this improvement brings in terms of estimation and prediction. We also
compare it with two other uses of computation: running EM from additional
random starts and initializing EM with Hartigan's algorithm.

We call the observed log-likelihood on the fitting sample the empirical
log-likelihood. This is the quantity that increases or stays constant
under an accepted H-EM update. We also report exact recovery of the
fitting labels, error in the fitted means, and held-out log-likelihood,
the average fitted log density on independent observations from the same
mixture.

In all simulation settings, the mixing weights are fixed and equal, the
covariance is $I_d$, and only the component means are fitted. Our main
experiments vary dimension and sample size while holding the Euclidean
separation between the component means fixed. This allows us to study how
the behavior of the algorithms depends on dimension relative to sample
size, without also increasing separation. Full design and implementation
details are in \cref{app:reproduction}.

A reference implementation is available at \url{https://github.com/Lederman-Group/Hartigan-EM}.

\subsection{Increasing dimension at fixed separation}
\label{sec:paired-design}

By rotational invariance, we choose coordinates in which the two component
means are
\[
\mu_1^\star=-(\Delta/2)e_1,
\qquad
\mu_2^\star=(\Delta/2)e_1,
\]
and vary
\[
n\in\{30,120,480\},\qquad
d\in\{20,40,60,100,160,250,400\},\qquad
\Delta\in\{3,8\}.
\]
The distance between the two means is therefore $\Delta$ for every $d$; the
choice of $e_1$ fixes only their orientation. Each of the 42 settings has 30
independent datasets, with equally many observations from each component.

For comparison, we include two random-center settings with $n=30$,
$d\in\{400,1600\}$, and independent $N(0,I_d/10)$ component means. These
reproduce the random-center design studied in
\citet{lederman2026catastrophic}, after
variance standardization. Since their separation grows with dimension, we
report them separately from the fixed-separation comparison.

Each dataset has one random balanced initial partition. We first run EM to
numerical convergence. From that fit, H-EM searches for an updated
responsibility vector for every observation, using the monotone iteration in
\eqref{eq:gaussian-local-update} initialized at the best vertex. We apply the
single-observation update giving the largest positive increase in the profiled
ELBO, run EM
again, and repeat until the search finds no improvement. The current
responsibility vector always remains a candidate, so an unsuccessful search
leaves the EM fit unchanged. We call an initial EM fit escaped if the first
search finds and accepts an improving update.

All fitting and solution selection use the fitting sample.
For each dataset, we draw a held-out sample of 4,000 i.i.d.\ observations
from the same mixture, independently of the fitting sample given the
true component means. We evaluate all methods on that held-out sample.
We report paired differences in held-out log-likelihood per observation,
with pointwise paired-bootstrap 95\% intervals across datasets.
The label and component-mean errors are defined in
\cref{app:binary-details}.

\begin{figure}[t]
\centering
\begin{tikzpicture}
\begin{groupplot}[
  group style={group size=2 by 2,horizontal sep=0.9cm,vertical sep=0.85cm},
  width=0.43\textwidth,height=4.0cm,
  xmode=log,log basis x=10,xmin=16,xmax=500,
  xtick={20,40,100,250,400},xticklabels={20,40,100,250,400},
  tick label style={font=\footnotesize},
  label style={font=\small},title style={font=\small},
  grid=major,grid style={gray!18},
  axis line style={gray!65},tick style={gray!65},
  error bars/error bar style={line width=.55pt},
  error bars/error mark options={rotate=90,mark size=1.4pt,line width=.55pt},
  clip=false,
]

\nextgroupplot[
  title={$\Delta=3$},ylabel={Escape proportion},
  ymin=-0.04,ymax=1.04,ytick={0,.5,1},xticklabels=\empty,
]
\addplot+[plotblue,solid,line width=.9pt,mark=*,mark size=2.4pt,
mark options={solid,fill=plotblue},xshift=-2pt,
error bars/.cd,y dir=both,y explicit]
table[x=d,y=mean,y error minus=minus,y error plus=plus] {
d mean minus plus
20  0 0 0.1135
40  0.5 0.1685 0.1685
60  0.8 0.1731 0.1049
100 1 0.1135 0
160 1 0.1135 0
250 1 0.1135 0
400 1 0.1135 0
};
\addplot+[plotvermillion,solid,line width=.9pt,mark=square*,
mark size=2.3pt,mark options={solid,fill=plotvermillion},
error bars/.cd,y dir=both,y explicit]
table[x=d,y=mean,y error minus=minus,y error plus=plus] {
d mean minus plus
20  0 0 0.1135
40  0 0 0.1135
60  0 0 0.1135
100 0 0 0.1135
160 0.6667 0.1789 0.1410
250 1 0.1135 0
400 1 0.1135 0
};
\addplot+[black,solid,line width=.9pt,mark=triangle*,mark size=2.6pt,
mark options={solid,fill=black},xshift=2pt,
error bars/.cd,y dir=both,y explicit]
table[x=d,y=mean,y error minus=minus,y error plus=plus] {
d mean minus plus
20  0 0 0.1135
40  0 0 0.1135
60  0 0 0.1135
100 0 0 0.1135
160 0 0 0.1135
250 0 0 0.1135
400 0 0 0.1135
};
\nextgroupplot[
  title={$\Delta=8$},
  ymin=-0.04,ymax=1.04,ytick={0,.5,1},
  yticklabels=\empty,xticklabels=\empty,
  legend style={at={(0.03,0.97)},anchor=north west,draw=none,fill=white,
    fill opacity=.85,text opacity=1,font=\footnotesize,row sep=-1pt},
]
\addplot+[plotblue,solid,line width=.9pt,mark=*,mark size=2.4pt,
mark options={solid,fill=plotblue},xshift=-2pt,
error bars/.cd,y dir=both,y explicit]
table[x=d,y=mean,y error minus=minus,y error plus=plus] {
d mean minus plus
20  0 0 0.1135
40  0 0 0.1135
60  0 0 0.1135
100 0 0 0.1135
160 0.1333 0.08024 0.1635
250 0.6667 0.1789 0.1410
400 1 0.1135 0
};
\addlegendentry{$n=30$}
\addplot+[plotvermillion,solid,line width=.9pt,mark=square*,
mark size=2.3pt,mark options={solid,fill=plotvermillion},
error bars/.cd,y dir=both,y explicit]
table[x=d,y=mean,y error minus=minus,y error plus=plus] {
d mean minus plus
20  0 0 0.1135
40  0 0 0.1135
60  0 0 0.1135
100 0 0 0.1135
160 0 0 0.1135
250 0 0 0.1135
400 0.06667 0.04819 0.1466
};
\addlegendentry{$n=120$}
\addplot+[black,solid,line width=.9pt,mark=triangle*,mark size=2.6pt,
mark options={solid,fill=black},xshift=2pt,
error bars/.cd,y dir=both,y explicit]
table[x=d,y=mean,y error minus=minus,y error plus=plus] {
d mean minus plus
20  0 0 0.1135
40  0 0 0.1135
60  0 0 0.1135
100 0 0 0.1135
160 0 0 0.1135
250 0 0 0.1135
400 0 0 0.1135
};
\addlegendentry{$n=480$}

\nextgroupplot[
  xlabel={Dimension $d$},
  ylabel={\shortstack{Held-out log-likelihood\\difference}},
  ylabel style={font=\footnotesize},
  ymin=-2.05,ymax=5.05,ytick={-2,0,2,4},
]
\addplot[gray,densely dotted,forget plot] coordinates {(20,0) (400,0)};
\addplot+[plotblue,solid,line width=.9pt,mark=*,mark size=2.4pt,
mark options={solid,fill=plotblue},xshift=-2pt,
error bars/.cd,y dir=both,y explicit]
table[x=d,y=mean,y error minus=minus,y error plus=plus] {
d mean minus plus
20  0 0 0
40  0.03671 0.03532 0.04509
60  0.03695 0.05433 0.05616
100 -0.1174 0.07177 0.07256
160 -0.6832 0.1104 0.1031
250 -1.187 0.1514 0.1572
400 -1.569 0.1953 0.1923
};
\addplot+[plotvermillion,solid,line width=.9pt,mark=square*,
mark size=2.3pt,mark options={solid,fill=plotvermillion},
error bars/.cd,y dir=both,y explicit]
table[x=d,y=mean,y error minus=minus,y error plus=plus] {
d mean minus plus
20  0 0 0
40  0 0 0
60  0 0 0
100 0 0 0
160 0.01654 0.02780 0.03422
250 -0.03613 0.03230 0.03097
400 -0.2158 0.04026 0.03836
};
\addplot+[black,solid,line width=.9pt,mark=triangle*,mark size=2.6pt,
mark options={solid,fill=black},xshift=2pt,
error bars/.cd,y dir=both,y explicit]
table[x=d,y=mean,y error minus=minus,y error plus=plus] {
d mean minus plus
20  0 0 0
40  0 0 0
60  0 0 0
100 0 0 0
160 0 0 0
250 0 0 0
400 0 0 0
};

\nextgroupplot[
  xlabel={Dimension $d$},
  ymin=-2.05,ymax=5.05,ytick={-2,0,2,4},yticklabels=\empty,
]
\addplot[gray,densely dotted,forget plot] coordinates {(20,0) (400,0)};
\addplot+[plotblue,solid,line width=.9pt,mark=*,mark size=2.4pt,
mark options={solid,fill=plotblue},xshift=-2pt,
error bars/.cd,y dir=both,y explicit]
table[x=d,y=mean,y error minus=minus,y error plus=plus] {
d mean minus plus
20  0 0 0
40  0 0 0
60  0 0 0
100 0 0 0
160 0.4328 0.4584 0.6643
250 3.175 0.9491 0.9542
400 4.403 0.2550 0.2451
};
\addplot+[plotvermillion,solid,line width=.9pt,mark=square*,
mark size=2.3pt,mark options={solid,fill=plotvermillion},
error bars/.cd,y dir=both,y explicit]
table[x=d,y=mean,y error minus=minus,y error plus=plus] {
d mean minus plus
20  0 0 0
40  0 0 0
60  0 0 0
100 0 0 0
160 0 0 0
250 0 0 0
400 -0.00002382 0.003769 0.003746
};
\addplot+[black,solid,line width=.9pt,mark=triangle*,mark size=2.6pt,
mark options={solid,fill=black},xshift=2pt,
error bars/.cd,y dir=both,y explicit]
table[x=d,y=mean,y error minus=minus,y error plus=plus] {
d mean minus plus
20  0 0 0
40  0 0 0
60  0 0 0
100 0 0 0
160 0 0 0
250 0 0 0
400 0 0 0
};
\end{groupplot}
\end{tikzpicture}
\caption{Controlled two-component mixtures at fixed separation. The columns
correspond to $\Delta\in\{3,8\}$ and the horizontal axis to
$d\in\{20,40,60,100,160,250,400\}$. Curves distinguish the three sample
sizes. The upper row gives the proportion of converged EM fits from which
H-EM escapes. The lower row gives the mean held-out log-likelihood difference
per observation, H-EM minus EM, so positive values favor H-EM. Each point
represents 30 independent datasets. Error bars are Wilson 95\% intervals
in the upper row and pointwise
paired-bootstrap 95\% intervals in the lower row. Small horizontal offsets
separate coincident points. }
\label{fig:binary-controlled}
\end{figure}
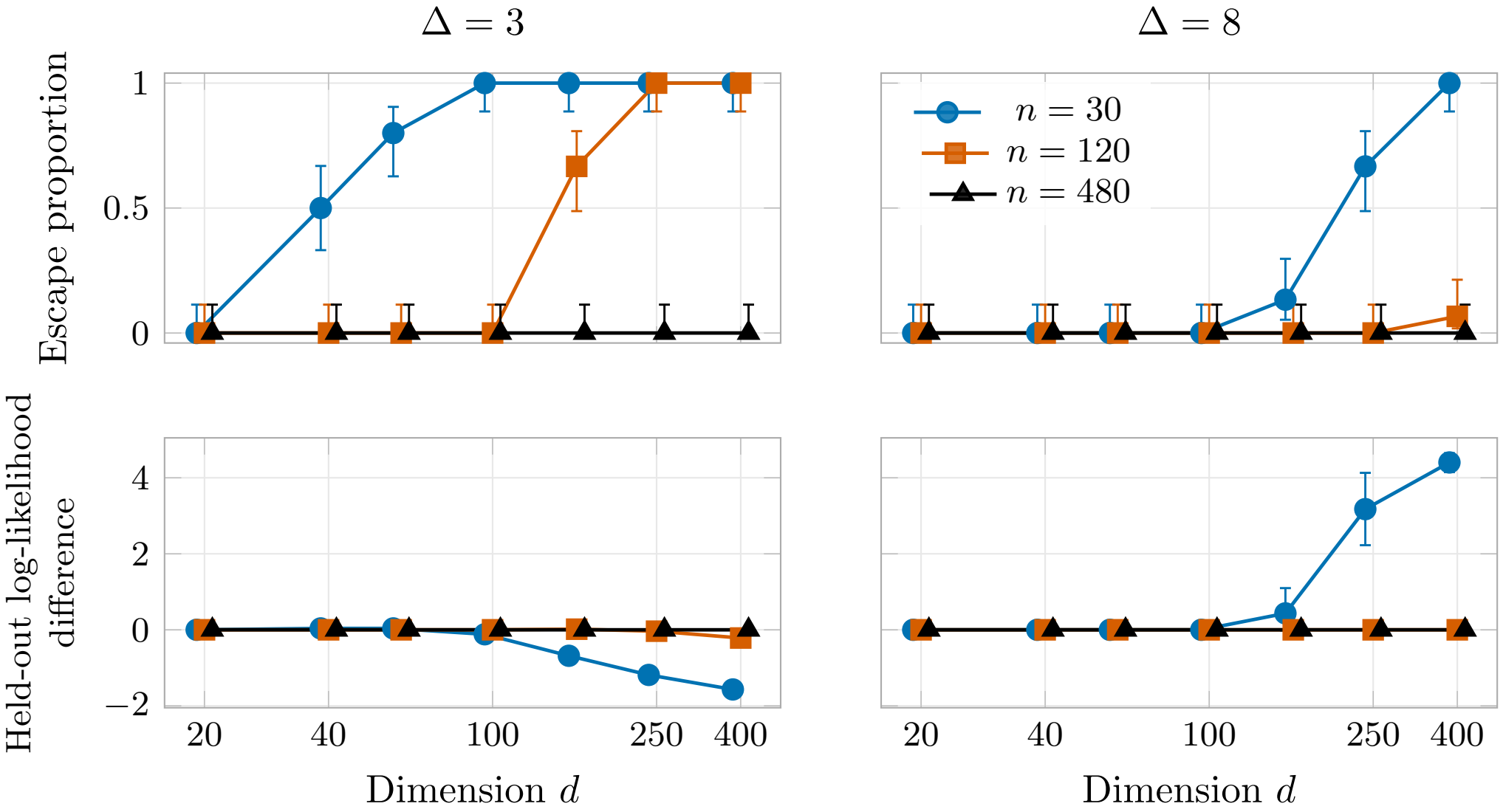

\subsection{Escaping EM and improving prediction}
\label{sec:paired-results}

The clearest improvement occurs at $(n,d,\Delta)=(30,400,8)$. Ordinary EM
recovers the labels on none of the 30 datasets, although it recovers them on
all 30 datasets at $d=20$ and $d=100$. H-EM escapes each of the 30 stalled
fits and achieves exact recovery on 29 of them. Mean held-out log-likelihood
increases by
$4.40\;[4.15,4.65]$ per observation, and mean squared component-mean error
decreases by $11.8\;[10.8,12.7]$.

Figure~\ref{fig:binary-controlled} shows how the transition occurs. With
$n=30$ and $\Delta=3$, the escape count rises from $0/30$ at $d=20$ to
$15/30$ at $d=40$, $24/30$ at $d=60$, and $30/30$ from $d=100$ onward.
With $\Delta=8$, no escape is detected through $d=100$; the counts then rise
to $4/30$ at $d=160$, $20/30$ at $d=250$, and $30/30$ at $d=400$.
Increasing the sample size delays this transition. For $n=120$ and
$\Delta=3$, it occurs between $d=100$ and $d=250$, while only two escapes
are detected for $\Delta=8$, both at $d=400$. No escape is detected for
$n=480$. Thus, escape frequency depends strongly on dimension relative to
sample size, with an additional dependence on separation. This behavior is
consistent with the sufficient condition in \cref{sec:gaussian-concavity}.

An increase in empirical log-likelihood can come with a decrease in
held-out log-likelihood. At $(n,d,\Delta)=(30,400,3)$, H-EM raises the
total empirical log-likelihood by
$74.3$ on average, while mean held-out log-likelihood decreases by
$1.57\;[1.38,1.76]$ per observation and component-mean error increases by
$5.6\;[4.7,6.5]$. In this weakly separated case, the improvement in the
empirical objective comes with worse estimation and prediction. The lower
row of \cref{fig:binary-controlled} makes the distinction clear: more
frequent escapes can accompany gains or losses in held-out log-likelihood.

The random-center settings provide two further examples in which escape is
statistically useful. With $n=30$, exact recovery rises from $0/30$ to
$28/30$ at $d=400$ and from $0/30$ to $30/30$ at $d=1600$. The
corresponding mean held-out log-likelihood gains per observation are
$6.09\;[5.66,6.47]$ and $29.3\;[27.1,31.1]$. Here separation also grows
with dimension, so these results complement the fixed-separation comparison.

We also consider three components, with means at the vertices of an
equilateral triangle of side length $\Delta\in\{3,8\}$,
$n\in\{60,180\}$, and $d\in\{20,200\}$. Each setting again contains 30
independent datasets. By rotational invariance, the orientation of the
triangle is immaterial. Here we apply one best single-observation update followed by EM to
convergence. At $(n,d,\Delta)=(60,200,8)$, H-EM escapes in $9/30$
datasets, exact recovery rises from $20/30$ to $24/30$, and mean held-out
log-likelihood increases by $0.22\;[0.03,0.55]$ per observation. The
improvement is therefore not confined to two components. Results for all
three-component settings and selected two-component settings are given in
\cref{fig:k3-controlled,tab:controlled-full}.

\subsection{The responsibility update and comparisons}
\label{sec:solver-comparison}

We first check whether the inexpensive monotone iteration finds the same
improvements as a more extensive search. We compare it with a search
restricted to vertices and with an independent grid search followed by
local numerical optimization. In the initial scans across the 42
fixed-separation two-component settings of \cref{sec:paired-design},
the monotone iteration misses
one observation with an improving update found by the grid-based search. The
same dataset has other improving observations, however, and both searches
select the same best update and make the same escape decision. They also agree
on which observations admit improvements in the
three-component study. These finite searches provide a check on the responsibility solver used in the experiments.

For the computational comparisons, we use the 18 fixed-separation settings
with $d\in\{20,100,400\}$ and the two random-center settings, giving 600
datasets. The full grid-based search and the comparison with random restarts
use a subset of six settings, all with $n=30$:
$(d,\Delta)\in\{100,400\}\times\{3,8\}$ and the two random-center
settings. Repeating the responsibility update and EM with the grid-based search gives
the same final empirical log-likelihood as the
monotone iteration on all 180 datasets in this subset.

The timed implementations reuse the same compiled routines for operations
shared by EM, H-EM, and Hartigan's algorithm.
We cache quantities that do not change
during fitting and compile the numerical loops with Numba. The algorithms,
initializations, and stopping rules are unchanged, and we checked that the
optimized implementations reproduce the original fitted solutions. Each
timing is repeated five times on a single thread. After the common
initialization, data preparation and all fitting steps are timed;
compilation and held-out evaluation are excluded.
Table~\ref{tab:runtime-comparison} gives the total CPU times, and
\cref{app:rescue-implementation} specifies the timing conventions.

For random restarts, the additional CPU budget on each dataset is the time
taken by H-EM after the shared initial EM fit, including its unsuccessful
final scan. Both methods retain that initial fit. Restarts may also retain
any iterate evaluated before the budget is exhausted, even if the restart
has not converged. Table~\ref{tab:cpu-comparison} reports the first of
five timing repetitions, which we chose in advance for the main comparison. At
$(n,d,\Delta)=(30,400,8)$, H-EM has the higher empirical log-likelihood on all
30 datasets. Exact recovery is $29/30$ for H-EM and $0/30$ for restarts,
with a mean held-out log-likelihood gain of $2.95\;[2.47,3.44]$ per observation.

\begin{table}[ht]
\centering
\small
\begin{tabular}{@{}rrccc@{}}
\toprule
&& Empirical log-likelihood & Exact recovery & Held-out log-likelihood\\
$d$ & $\Delta$ & wins/losses/ties & H-EM : restarts & difference [95\% interval]\\
\midrule
100 & $3$ & 27/2/1 & 0/30 : 0/30 & $0.01\;[-0.07,0.08]$\\
100 & $8$ & 0/0/30 & 30/30 : 30/30 & $0.00\;[0.00,0.00]$\\
400 & $3$ & 30/0/0 & 0/30 : 0/30 & $-0.97\;[-1.15,-0.76]$\\
400 & $8$ & 30/0/0 & 29/30 : 0/30 & $2.95\;[2.47,3.44]$\\
400 & $\text{random}$ & 25/0/5 & 28/30 : 5/30 & $2.68\;[1.85,3.49]$\\
1600 & $\text{random}$ & 28/0/2 & 30/30 : 3/30 & $13.83\;[11.37,16.20]$\\
\bottomrule
\end{tabular}
\caption{H-EM and random EM restarts under the same additional CPU budget,
using the first timing repetition, chosen in advance for the main comparison.
All settings have $n=30$
and contain 30 independent datasets. Wins, losses, and ties compare H-EM
with restarts by empirical log-likelihood, with differences of at most
$10^{-7}$ treated as ties. Exact recovery is a count out of 30. Held-out
differences are H-EM minus restarts, per observation, with pointwise paired
95\% bootstrap intervals. Positive values favor H-EM. ``Random'' denotes
independent $N(0,I_d/10)$ component means.}
\label{tab:cpu-comparison}
\end{table}

The empirical log-likelihood win, loss, and tie counts are unchanged across all
five repetitions in five of the six settings. At $(30,100,3)$, H-EM wins
between 25 and 27 comparisons, loses between two and four, and ties once.
At $(30,400,3)$, H-EM has higher empirical log-likelihood in all 30
comparisons and lower mean held-out log-likelihood. These are
comparisons under the measured CPU budgets; the number of restarts that fit
within them depends on the implementation and timing variation.

The comparison with hard assignments is equally important. Restricting the
responsibility update to simplex vertices gives numerically identical
final empirical log-likelihoods and the same label errors on the fitting
sample as H-EM on all 600
datasets.
We also initialize EM with Hartigan's sequential $k$-means algorithm,
starting from the shared initial partition. Using hard-assignment fitting
to initialize EM has already been considered by \citet{nielsen2012kmle}.
Here Hartigan followed by EM recovers the labels on the same datasets as
H-EM. On some datasets the empirical log-likelihood and label assignments
differ.

At $(30,400,8)$, Hartigan followed by EM reaches the same empirical
log-likelihood as H-EM on all 30 datasets and also recovers the labels on 29 of
them. Its median total CPU time is $0.39$ milliseconds, compared with
$1.25$ milliseconds for H-EM, $1.12$ milliseconds for vertex-only updates
followed by EM, and $33.80$ milliseconds for H-EM with the reference
responsibility search. H-EM timings include the initial EM fit, whose median time is
$0.11$ milliseconds. Thus, in this setting, Hartigan initialization achieves
the same recovery at lower cost. It is not uniformly faster across the
grid, as \cref{tab:runtime-comparison} shows. The binary experiments support
looking beyond the initial EM fit, but do not establish a statistical
advantage of soft updates over these hard-assignment alternatives.

Soft updates can nevertheless produce additional observation-level moves. In
the three-component study, an interior responsibility vector improves the
objective for 14 observations even though assigning the observation entirely
to any single component does not. All
14 occur at $(n,d,\Delta)=(180,200,3)$. Every affected dataset also has an
improving hard move at another observation. These examples therefore show
additional flexibility at the observation level, without showing that
softness is necessary for escape.

\section{Discussion and future work}
\label{sec:discussion}
\bgroup

Our work raises various questions.
The main theoretical one is to characterize when the strict improvement
condition actually holds at finite noise. H-EM has an optimization advantage
over EM precisely at an EM fixed point admitting an observation $i$ and a
candidate distribution $u$ for which
\[
\sup_{\vartheta\in\Theta}F((r_{-i},u),\vartheta)>F(r,\theta).
\]
For the high-dimensional random model of
\citet{lederman2026catastrophic}, a finite-noise theory would need to show that
such an update exists with high probability and that, after refitting, every
observation remains strictly closer to its selected component than to the
alternatives. The small-variance analysis of Section~\ref{sec:hard-limit} identifies the two margins that
would need to be controlled: the difference between the best and second-best
Hartigan insertion costs, and the difference between the nearest and
second-nearest squared distances after refitting.

A separate question is when optimization improvement translates into better
estimation or prediction. Empirical log-likelihood ascent alone cannot provide that
guarantee, especially under weak separation. It would be useful to characterize
the regimes in which an improving update also reduces parameter or clustering
error, and to study whether regularization or model selection can prevent
statistically harmful escapes. A related empirical question is whether soft
responsibility updates ever provide a systematic advantage over vertex-only
updates or Hartigan initialization.

This work is motivated primarily by cryo-electron microscopy (cryo-EM),
a leading technique for determining the three-dimensional structures of
biological macromolecules~\cite{bendory2020single}.
Expectation-maximization (EM) is central to cryo-EM reconstruction.
Understanding its behavior in this setting requires extending the
simplified model studied here to capture how severe measurement noise
and high dimensionality interact with the geometry of the likelihood.

The explicit Gaussian analysis assumes fixed positive weights and known
spherical covariance. The experiments additionally use balanced fitting
samples and at most three components. Extending the method to learned weights
and covariance matrices, unbalanced mixtures, and larger numbers of components
will change both the profiled objective and the numerical search. More broadly,
other latent-variable models are promising when profiling the shared parameter
leaves a low-dimensional optimization over one latent distribution.

Finally, the absence of an improving one-observation update does not exclude
an improvement obtained by updating several observations jointly.
Profiling two or more latent distributions could escape additional fixed
points, at the cost of a higher-dimensional search. Developing computationally
tractable multi-observation updates and extending
\cref{thm:conditional-convergence} to approximate updates are natural
directions for future work.
\egroup

\section*{Acknowledgments}
T.B. is supported in part by NSF-BSF under grant 2024791 and in part by ISF under grant 1046/26.
R.R.L. is supported in part by the Alfred P. Sloan Foundation (FG-2023-20853) and the Simons Foundation (1288155).

\newpage
\appendix
\crefalias{section}{appendix}
\crefalias{subsection}{appendix}
\crefalias{subsubsection}{appendix}

\section{Convergence of exact H-EM and the gain from refitting}
\label{app:general-proofs}

We give conditions under which repeated exact H-EM updates approach
the fixed-point set characterized in \cref{sec:terminality}. We also derive
the ELBO gain from changing one latent distribution and refitting in the
exponential-family setting of \cref{sec:exponential-family-gain}.

\subsection{Convergence of repeated exact updates}

We use the tie rule of \cref{sec:terminality}. Let $T_i$ denote the exact
update at $i$, including the final E-step. For a sequence of observation
indices $(i_t)_{t\ge0}$, write
\begin{equation}
s^{t+1}=T_{i_t}(s^t),
\qquad
\Lambda(r,\theta)=\ellobs(\theta),
\qquad
\cT=\{s\in\mathcal S:s\text{ is exact H-EM terminal}\}.
\label{eq:convergence-notation}
\end{equation}
Here, terminality means that \eqref{eq:hem-terminal} holds.

\begin{theorem}[Conditional convergence of exact H-EM]
\label{thm:conditional-convergence}
Let $\mathcal S$ be a nonempty compact metric space of posterior-tight
states, invariant under the exact updates just defined. Suppose the maps
$T_i:\mathcal S\to\mathcal S$ and $\Lambda$ are continuous. Assume that the
sequence of updates can be divided into consecutive blocks of uniformly
bounded length, with every observation updated at least once in each block.
Then every accumulation
point is exact H-EM terminal, $\cT$ is nonempty and closed, and
\begin{equation}
\operatorname{dist}(s^t,\cT)\longrightarrow0.
\label{eq:terminal-set-convergence}
\end{equation}
All accumulation points have the same likelihood. If $\cT$ consists of a
single state, the full sequence converges to it.
\end{theorem}

The assumptions require the parameter fits and posteriors to be well
defined throughout $\mathcal S$. For mixtures, this may require component
masses bounded away from zero. Compactness alone does not ensure this,
nor does a finite numerical search ensure the exact maximization required
by the theorem.

To prove the result, we first characterize updates with zero gain. For a
posterior-tight state $s=(r,\theta)$, let
\begin{equation}
\mathcal A_i(s)=\Lambda(T_i(s))-\Lambda(s).
\label{eq:completed-gain-function}
\end{equation}
Call $s$ \emph{$i$-terminal} if neither an ordinary M-step nor changing
$r_i$ and refitting can improve $F$, that is, if
\begin{equation}
\begin{gathered}
\sup_{\vartheta\in\Theta}F(r,\vartheta)=\ellobs(\theta),\\
\sup_{\vartheta\in\Theta}F((r_{-i},u),\vartheta)\le \sup_{\vartheta\in\Theta}F(r,\vartheta)
\quad\text{for every admissible }u.
\end{gathered}
\label{eq:i-terminal}
\end{equation}

\begin{lemma}[Zero gain and fixed points]
\label{lem:zero-gain}
Under the preceding convention for ties,
\begin{equation}
\mathcal A_i(s)=0
\quad\Longleftrightarrow\quad
T_i(s)=s
\quad\Longleftrightarrow\quad
s\text{ is $i$-terminal}.
\label{eq:zero-gain-equivalence}
\end{equation}
Moreover, $\mathcal A_i(s)\ge0$ for every $s\in\mathcal S$.
\end{lemma}

\begin{proof}
The inequalities in \eqref{eq:exact-row-chain} give $\mathcal A_i(s)\ge0$.
If the likelihood gain is zero, both the ordinary M-step and the exact
H-EM refit attain $F(r,\theta)=\ellobs(\theta)$. The joint maximization
in the exact update then gives \eqref{eq:i-terminal}. At an $i$-terminal
state, the tie rule retains the current latent distribution and parameter.
The final E-step returns $s$, since $r$ is already the posterior at
$\theta$. Finally, $T_i(s)=s$ implies $\mathcal A_i(s)=0$.
\end{proof}

\begin{proof}[Proof of \cref{thm:conditional-convergence}]
The sequence $\Lambda(s^t)$ is nondecreasing and bounded above, since
$\Lambda$ is continuous on compact $\mathcal S$. It therefore converges
to a finite value $L_\infty$.

Let $B$ bound the block lengths and $y^b$ be the state at the beginning
of block $b$. Consider a convergent subsequence $y^{b_j}\to y^\star$.
Only finitely many sequences of at most $B$ observation indices are
possible. Along a further subsequence the blocks therefore use the same
sequence $w=(i_1,\ldots,i_m)$, which contains every observation. Write
\begin{equation}
T_w=T_{i_m}\circ\cdots\circ T_{i_1}.
\end{equation}
The likelihoods at both ends of each block converge to $L_\infty$.
Continuity thus gives
\begin{equation}
\Lambda(T_w(y^\star))-\Lambda(y^\star)=0.
\label{eq:epoch-zero-gain}
\end{equation}
This difference is a sum of nonnegative gains, so every gain is zero.
By \cref{lem:zero-gain}, the first update leaves $y^\star$ unchanged.
Applying the same argument successively shows that
$T_{i_j}(y^\star)=y^\star$ for every $j$. Since every observation occurs
in the block, $y^\star$ is H-EM terminal.

Now consider any convergent subsequence of iterates. Each iterate is at
most $B$ updates from the start of its block. Pass to a further
subsequence on which those updates follow the same sequence and the
states at the starts of the blocks converge. Their limit is terminal
by the preceding argument. Each update fixes this limit, so by continuity
the iterates converge to the same terminal state.

By \cref{lem:zero-gain},
\begin{equation}
\cT=\bigcap_i\{s\in\mathcal S:T_i(s)=s\}.
\label{eq:terminal-common-fixed-set}
\end{equation}
This set is closed by continuity and nonempty because compactness supplies
an accumulation point. If
$\operatorname{dist}(s^t,\cT)$ did not tend to zero, a subsequence would
stay a positive distance from $\cT$. Compactness would then give an
accumulation point outside $\cT$, a contradiction. Every accumulation
point has likelihood $L_\infty$ by continuity. If $\cT$ contains only
one state, convergence in distance to $\cT$ is convergence to that state.
\end{proof}

\subsection{ELBO gain from refitting}
\label{app:refit-gain}

Here we change the latent distribution first and then refit the parameter.
Let $r$ be the posterior at $\theta$, put $\bar r=(r_{-i},u)$, and let
$\theta^+$ maximize $F(\bar r,\cdot)$. In the setting of
\cref{sec:exponential-family-gain}, whenever the terms are finite,
\begin{equation}
F(\bar r,\theta^+)-F(r,\theta)
=D_{A_{\bar r}}(\theta,\theta^+)-\KL(u\|r_i).
\label{eq:refit-gain}
\end{equation}
By \eqref{eq:free-energy-identity}, changing $r_i$ to $u$ at $\theta$
lowers the ELBO by $\KL(u\|r_i)$. By \eqref{eq:freeenergyform} and
$T(\bar r)=\nabla A_{\bar r}(\theta^+)$, refitting then raises it by
$D_{A_{\bar r}}(\theta,\theta^+)$.

\section{Gaussian derivations and the small-variance limit}
\label{app:gaussian-proofs}

We derive the profiled Gaussian objective of \cref{sec:gaussian-analysis}
and show that its maximizers lie in the interior of the simplex at positive
variance. The small-variance proof follows the responsibility update, the
mean refit, and the final E-step.

\subsection{Profiling the means and updating one responsibility}
\label{app:gaussian-mean-profile}

\begin{proof}[Proof of \cref{lem:gaussian-profile}]
For fixed responsibilities, only the weighted squared-error term in the
Gaussian ELBO depends on the means:
\begin{equation}
F(r,\mu)
=-\frac{nd}{2}\log(2\pi\sigma^2)
+\sum_iH(r_i)+\sum_{i,k}r_{ik}\log\pi_k
-\frac{1}{2\sigma^2}\sum_{i,k}r_{ik}
\lVert x_i-\mu_k\rVert^2.
\label{eq:gaussian-unprofiled}
\end{equation}
For each component with $R_k>0$, expanding the square gives
\begin{equation}
\sum_i r_{ik}\lVert x_i-\mu_k\rVert^2
=\sum_i r_{ik}\lVert x_i\rVert^2
-2\mu_k^\top m_k+R_k\lVert\mu_k\rVert^2.
\label{eq:gaussian-complete-square}
\end{equation}
This quadratic is strictly convex in $\mu_k$, with a unique minimum at
$m_k/R_k$, proving \eqref{eq:gaussian-mean-profile}. Substituting into
\eqref{eq:gaussian-unprofiled} and using $\sum_k r_{ik}=1$ gives
\eqref{eq:gaussian-profile}.
\end{proof}

\begin{proof}[Proof of \cref{thm:gaussian-row}]
Replacing $r_i$ by $u$ changes the component statistics to
\begin{equation}
R_k(u)=A_k+u_k,
\qquad
m_k(u)=A_k\nu_k+u_kx_i.
\label{eq:block-updated-statistics}
\end{equation}
To isolate the terms depending on $u$, we use the identity, valid for
$A>0$ and $u\ge0$,
\begin{equation}
\frac{\lVert A\nu+ux\rVert^2}{A+u}
=A\lVert\nu\rVert^2+u\lVert x\rVert^2
-\frac{Au}{A+u}\lVert x-\nu\rVert^2.
\label{eq:weighted-merge-identity}
\end{equation}
Substitute \eqref{eq:block-updated-statistics} into
\eqref{eq:gaussian-profile} and apply \eqref{eq:weighted-merge-identity}.
The terms $A_k\lVert\nu_k\rVert^2$ are constant in $u$, while the terms
$u_k\lVert x_i\rVert^2$ sum to
$\lVert x_i\rVert^2$. The remaining terms give
\eqref{eq:gaussian-row}. The fitted means in
\eqref{eq:gaussian-row-means} follow from the updated statistics.
\end{proof}

For a hard cell, set $A=A_k$, $\nu=\nu_k$, $x=x_i$, and $u=1$
in \eqref{eq:weighted-merge-identity}. The sum of squared norms
increases by $\|x_i\|^2$ upon insertion, so the increase in refitted
squared error is $d_k$ in \eqref{eq:insertion-cost-prelim}.

\subsection{Curvature and interior maximizers}
\label{app:gaussian-curvature}

The objective $g_i$ can have positive curvature even with two components. For
$A>0$, let $h_A(s)=As/(A+s)$. Then
\begin{equation}
h_A''(s)=-\frac{2A^2}{(A+s)^3}<0,
\qquad 0\le s\le1.
\label{eq:finite-mass-curvature}
\end{equation}
Thus $D_i$ in \eqref{eq:distance-functional} is concave, but it enters
$g_i$ with a minus sign. For example, take two components with
$A_1=A_2=1$ and both squared distances equal to $L$. Writing
$u=(s,1-s)$, we obtain
\begin{equation}
g_i''(1/2)=-4+\frac{16L}{27\sigma^2}.
\label{eq:positive-curvature-example}
\end{equation}
This is positive when $L>27\sigma^2/4$, so concavity can fail even
with two components.

At positive variance, however, every maximizer lies in the interior of
the simplex. To see this, suppose $u_k=0$ at a maximizer and choose
$\ell$ with $u_\ell>0$. Moving mass $\varepsilon$ from $\ell$ to $k$
changes the entropy by
\begin{equation}
-\varepsilon\log\varepsilon
+\varepsilon(1+\log u_\ell)+O(\varepsilon^2).
\label{eq:entropy-boundary-gain}
\end{equation}
The weight term changes by $O(\varepsilon)$. Since all $A_k>0$, the
distance term has bounded first derivatives and also changes by
$O(\varepsilon)$. The positive term $-\varepsilon\log\varepsilon$
dominates these changes as $\varepsilon\downarrow0$, contradicting
maximality.

\subsection{Small-variance limit of the full update}
\label{app:completed-limit}

\begin{proof}[Proof of \cref{prop:completed-hard-limit}]
Let $c_j$ be the label of observation $j$ in $P$, and let $r$ be the
posterior responsibilities at $\theta$. We suppress dependence on
$\sigma$. Since $\theta\to\mu(P)$ and every observation is uniquely
nearest to its own centroid, for $k\ne c_j$ we have
\begin{equation}
\frac{r_{jk}}{r_{j,c_j}}
=
\frac{\pi_k}{\pi_{c_j}}
\exp\!\left(
-\frac{\|x_j-\theta_k\|^2-\|x_j-\theta_{c_j}\|^2}
{2\sigma^2}
\right)
\longrightarrow 0.
\label{eq:posterior-hardening-ratio}
\end{equation}
Thus $r\to\mathbf{1}_P$.

The leave-one-out statistics therefore converge to those of $P$ with
observation $i$ removed. All limiting masses are positive, so
\[
D_i(e_k)\longrightarrow d_k,
\]
where $d_k$ is the hard insertion cost. The best destination $h$ is
unique. Hence, for sufficiently small $\sigma$, every other vertex
value exceeds $D_i(e_h)$ by at least $\delta_H/2$, where $\delta_H$
is defined in \eqref{eq:hartigan-gap}. Applying the argument of
\cref{thm:row-hardening} to these statistics gives
\begin{equation}
1-u_h
\le \frac{4\sigma^2 C_\pi}{\delta_H}
\longrightarrow 0.
\label{eq:varying-row-hardening}
\end{equation}
Consequently, $u\to e_h$, the vertex for the best Hartigan destination.

Combining the limits of $r$ and $u$, the refitted means satisfy
\begin{equation}
\theta_k^+
=
\frac{\sum_{j\ne i}r_{jk}x_j+u_kx_i}
{\sum_{j\ne i}r_{jk}+u_k}
\longrightarrow \mu_k(P'),
\qquad k=1,\ldots,K.
\label{eq:profiled-means-hard-limit}
\end{equation}
Every observation has a unique nearest centroid in $P'$. Repeating
\eqref{eq:posterior-hardening-ratio} at $\theta^+$ therefore gives
$r^+\to\mathbf{1}_Q$. Thus the final E-step becomes the Lloyd
assignment at the refitted centroids, proving
\eqref{eq:completed-hard-limit}.

Finally, if $h$ differs from the current label of $i$, uniqueness of
the best insertion makes the relocation strict. By
\cref{thm:hartigan-lloyd-escape}, $\SSE(Q)<\SSE(P)$, and hence
$Q\ne P$.
\end{proof}

\section{Experiment and implementation details}
\label{app:reproduction}

We specify how the errors and intervals in \cref{sec:numerical} are
computed and give additional results. We also record the numerical
tolerances and how the CPU times are measured.

\subsection{Design and reported quantities}
\label{app:binary-details}

Each fitting sample contains exactly $n/K$ observations per component.
In the independent held-out sample of \cref{sec:paired-design}, the
component labels are drawn independently with probability $1/K$ for
each component. We initialize EM at the empirical means of an
independently sampled balanced partition. The responsibility totals $R_k$
can vary during fitting.
The two-component study comprises 44 settings and 1,320 independent
datasets, and the three-component study eight settings and 240 datasets.

For fitted means, we report the component-mean error
\[
\min_{\tau\in\mathfrak S_K}\frac1K
\sum_{k=1}^K\|\widehat\mu_{\tau(k)}-\mu_k^\star\|^2.
\]
To compute label errors, we assign each observation to the component
with largest posterior probability and minimize the misclassification
fraction over label permutations, separately on the fitting and
held-out samples. Exact recovery means zero label error on the fitting
sample.

The 95\% intervals use paired percentile bootstrap resampling with
2,000 resamples of datasets, except for proportions, for which we use
Wilson's formula. All intervals are pointwise, without adjustment for
comparisons across settings.

\begin{table}[p]
\centering
\small
\begin{tabular}{@{}rrrrccc@{}}
\toprule
$K$ & $n$ & $d$ & $\Delta$ & Escapes & Exact recovery & Held-out log-likelihood\\
&&&& /30 & EM $\to$ H-EM & difference [95\% interval]\\
\midrule
2 & 30 & 20 & $3$ & 0 & $1\to 1$ & $0.00\;[0.00,0.00]$\\
2 & 30 & 20 & $8$ & 0 & $30\to 30$ & $0.00\;[0.00,0.00]$\\
2 & 30 & 100 & $3$ & 30 & $0\to 0$ & $-0.12\;[-0.19,-0.04]$\\
2 & 30 & 100 & $8$ & 0 & $30\to 30$ & $0.00\;[0.00,0.00]$\\
2 & 30 & 400 & $3$ & 30 & $0\to 0$ & $-1.57\;[-1.76,-1.38]$\\
2 & 30 & 400 & $8$ & 30 & $0\to 29$ & $4.40\;[4.15,4.65]$\\
2 & 120 & 20 & $3$ & 0 & $0\to 0$ & $0.00\;[0.00,0.00]$\\
2 & 120 & 20 & $8$ & 0 & $30\to 30$ & $0.00\;[0.00,0.00]$\\
2 & 120 & 100 & $3$ & 0 & $0\to 0$ & $0.00\;[0.00,0.00]$\\
2 & 120 & 100 & $8$ & 0 & $30\to 30$ & $0.00\;[0.00,0.00]$\\
2 & 120 & 400 & $3$ & 30 & $0\to 0$ & $-0.22\;[-0.26,-0.18]$\\
2 & 120 & 400 & $8$ & 2 & $28\to 28$ & $0.000\;[-0.004,0.004]$\\
2 & 480 & 20 & $3$ & 0 & $0\to 0$ & $0.00\;[0.00,0.00]$\\
2 & 480 & 20 & $8$ & 0 & $28\to 28$ & $0.00\;[0.00,0.00]$\\
2 & 480 & 100 & $3$ & 0 & $0\to 0$ & $0.00\;[0.00,0.00]$\\
2 & 480 & 100 & $8$ & 0 & $30\to 30$ & $0.00\;[0.00,0.00]$\\
2 & 480 & 400 & $3$ & 0 & $0\to 0$ & $0.00\;[0.00,0.00]$\\
2 & 480 & 400 & $8$ & 0 & $28\to 28$ & $0.00\;[0.00,0.00]$\\
2 & 30 & 400 & $\text{random}$ & 30 & $0\to 28$ & $6.09\;[5.66,6.47]$\\
2 & 30 & 1600 & $\text{random}$ & 30 & $0\to 30$ & $29.25\;[27.08,31.11]$\\
\midrule
3 & 60 & 20 & $3$ & 0 & $0\to 0$ & $0.00\;[0.00,0.00]$\\
3 & 60 & 20 & $8$ & 0 & $29\to 29$ & $0.00\;[0.00,0.00]$\\
3 & 60 & 200 & $3$ & 30 & $0\to 0$ & $-0.11\;[-0.14,-0.08]$\\
3 & 60 & 200 & $8$ & 9 & $20\to 24$ & $0.22\;[0.03,0.55]$\\
3 & 180 & 20 & $3$ & 0 & $0\to 0$ & $0.00\;[0.00,0.00]$\\
3 & 180 & 20 & $8$ & 0 & $28\to 28$ & $0.00\;[0.00,0.00]$\\
3 & 180 & 200 & $3$ & 30 & $0\to 0$ & $-0.008\;[-0.017,-0.001]$\\
3 & 180 & 200 & $8$ & 0 & $29\to 29$ & $0.00\;[0.00,0.00]$\\
\bottomrule
\end{tabular}
\caption{Selected escape, exact-recovery, and held-out log-likelihood results, with 30
independent datasets in every setting. The two-component rows give
$d\in\{20,100,400\}$ and the random-center settings; the full dimension grid
is shown in \cref{fig:binary-controlled}. All three-component settings are
included. Escapes are detected at the initial converged EM fit.
For $K=2$, H-EM alternates a best single-observation update with rerunning EM to convergence
until no improvement is found; for $K=3$, it uses one best single-observation update followed
by an EM run to convergence. Exact-recovery entries are counts out of 30, and
held-out log-likelihood differences are per observation. Values are rounded to
the displayed precision. ``Random'' denotes independent $N(0,I_d/10)$ means.}
\label{tab:controlled-full}
\end{table}

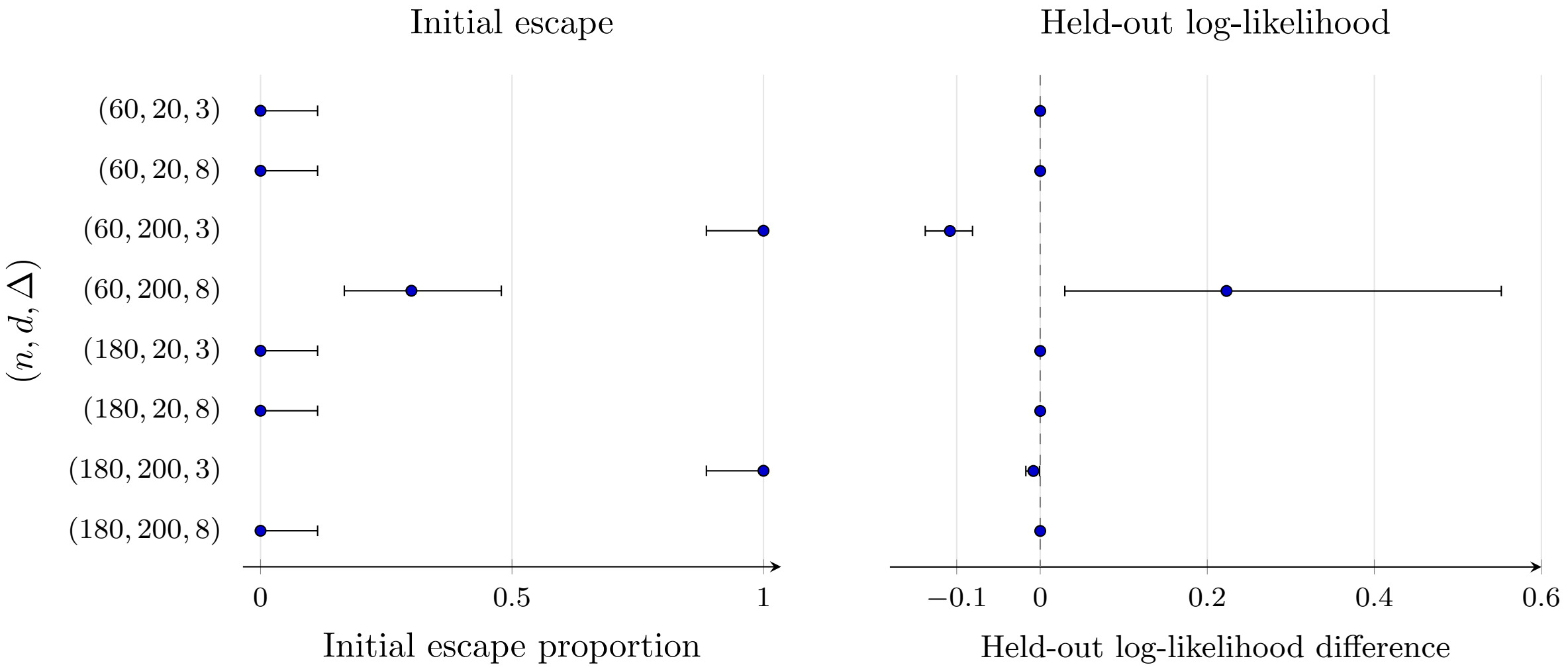
\begin{figure}[t]
\centering
\begin{minipage}[t]{0.49\textwidth}
\centering
\begin{tikzpicture}
\begin{axis}[
width=0.86\linewidth,height=6.5cm,
axis x line=bottom,axis y line=left,
y axis line style={draw=none},ytick style={draw=none},
tick label style={font=\scriptsize},label style={font=\small},
title style={font=\small},
title={Initial escape},xlabel={Initial escape proportion},
ymin=-0.6,ymax=7.6,y dir=reverse,
ytick={0,1,2,3,4,5,6,7},
yticklabels={{$(60,20,3)$},{$(60,20,8)$},{$(60,200,3)$},{$(60,200,8)$},{$(180,20,3)$},{$(180,20,8)$},{$(180,200,3)$},{$(180,200,8)$}},
ylabel={$(n,d,\Delta)$},
xmin=-0.035,xmax=1.035,xtick={0,0.5,1},
xmajorgrids=true,grid style={gray!20},
]
\addplot+[only marks,mark=*,mark size=1.5pt,black,
error bars/.cd,x dir=both,x explicit]
table[x=mean,y=row,x error minus=minus,x error plus=plus] {
row mean minus plus
0 0 0 0.1135
1 0 0 0.1135
2 1 0.1135 0
3 0.3 0.1334 0.1788
4 0 0 0.1135
5 0 0 0.1135
6 1 0.1135 0
7 0 0 0.1135
};
\end{axis}
\end{tikzpicture}
\end{minipage}
\hfill
\begin{minipage}[t]{0.49\textwidth}
\centering
\begin{tikzpicture}
\begin{axis}[
width=\linewidth,height=6.5cm,
axis x line=bottom,axis y line=none,
tick label style={font=\scriptsize},label style={font=\small},
title style={font=\small},
title={Held-out log-likelihood},xlabel={Held-out log-likelihood difference},xlabel style={font=\footnotesize},
ymin=-0.6,ymax=7.6,y dir=reverse,
ytick={0,1,2,3,4,5,6,7},
yticklabels={{},{},{},{},{},{},{},{}},
xmin=-0.18,xmax=0.6,xtick={-0.1,0,0.2,0.4,0.6},
xmajorgrids=true,grid style={gray!20},
]
\addplot[gray,dashed,forget plot] coordinates {(0,-0.6) (0,7.6)};
\addplot+[only marks,mark=*,mark size=1.5pt,black,
error bars/.cd,x dir=both,x explicit]
table[x=mean,y=row,x error minus=minus,x error plus=plus] {
row mean minus plus
0 0 0 0
1 0 0 0
2 -0.1081 0.02954 0.02705
3 0.2230 0.1936 0.3290
4 0 0 0
5 0 0 0
6 -0.008208 0.009034 0.007385
7 0 0 0
};
\end{axis}
\end{tikzpicture}
\end{minipage}
\caption{Controlled three-component mixtures after one H-EM update followed
by an EM run to convergence. Each row corresponds to the parameter triple
$(n,d,\Delta)$ shown at left and contains 30 independent datasets. The left
panel gives the proportion of converged EM fits from which H-EM escapes, with
Wilson 95\% intervals. The right panel gives the mean held-out log-likelihood
difference per observation, H-EM minus EM, with pointwise paired-bootstrap
95\% intervals.}
\label{fig:k3-controlled}
\end{figure}

\subsection{Solvers, stopping rules, and timing}
\label{app:rescue-implementation}

For the update schedules in \cref{sec:paired-design,sec:paired-results},
we require $g_i(u)-g_i(r_i)>10^{-7}$ for acceptance and check the
full ELBO and empirical log-likelihood at the refit.

EM stops when both the largest component-mean displacement, divided by one
plus the largest current mean norm, and the next empirical log-likelihood
gain are at most $10^{-9}$. The iteration cap is 10,000. The monotone
iteration stops when the largest coordinate change is at most $10^{-10}$,
with a cap of 1,000 iterations. The repeated two-component procedure has a
cap of 100 accepted observation updates. No reported H-EM run reached these caps,
and all its EM fits converged. We check the responsibility update
against grid searches followed by local refinement, on the interval
for two components and on the simplex for three. Each search includes
the current responsibility vector.

Hartigan's algorithm starts from the shared initial hard partition and
visits observations in order. A relocation is accepted if it reduces
squared error by more than $10^{-10}$ and does not empty a component. The
procedure stops after a pass with no relocation, with a cap of 1,000
sweeps, and EM is then run from the resulting centroids.

The grid-based search retains its SciPy root and local
optimization routines. Posterior evaluations are reused where possible.
To verify the optimized implementations, we compare the selected
responsibility vectors, relocation sequences, fitted means, and empirical
log-likelihoods with those from the original implementations.

We measure process CPU time under the convention in
\cref{sec:solver-comparison}. Warm-up, data generation, and independent
validation also take place outside the timers. Total H-EM time includes the
initial EM fit, every accepted update and subsequent EM run, and the final
unsuccessful scan. The vertex and grid-based procedures use the same
convention. Hartigan followed by EM includes both stages, starting from
the common initial partition. We rotate the method order across the five
repetitions. We first take the median across repetitions for each dataset,
then the median across the 30 datasets in a setting.

The restart budget in \cref{sec:solver-comparison} covers initialization
and all subsequent EM computations. Candidates evaluated after the
deadline are discarded. We use the same restart random stream in all five
repetitions. The confidence intervals resample datasets from the main
timing comparison.

\begin{table}[ht]
\centering
\small
\begin{tabular}{@{}rrrccccc@{}}
\toprule
$n$ & $d$ & $\Delta$ & EM & H-EM & Vertex & Hartigan + EM & Grid + local\\
\midrule
30 & 20 & $3$ & 0.11 & 0.24 & 0.20 & 0.18 & --\\
30 & 20 & $8$ & 0.03 & 0.12 & 0.10 & 0.09 & --\\
30 & 100 & $3$ & 0.17 & 0.79 & 0.68 & 0.25 & 20.89\\
30 & 100 & $8$ & 0.09 & 0.27 & 0.19 & 0.17 & 1.82\\
30 & 400 & $3$ & 0.11 & 0.85 & 0.73 & 0.49 & 34.99\\
30 & 400 & $8$ & 0.11 & 1.25 & 1.12 & 0.39 & 33.80\\
120 & 20 & $3$ & 0.18 & 0.37 & 0.26 & 0.31 & --\\
120 & 20 & $8$ & 0.05 & 0.15 & 0.13 & 0.14 & --\\
120 & 100 & $3$ & 0.98 & 1.22 & 1.09 & 1.69 & --\\
120 & 100 & $8$ & 0.10 & 0.22 & 0.19 & 0.35 & --\\
120 & 400 & $3$ & 1.18 & 10.06 & 8.82 & 2.44 & --\\
120 & 400 & $8$ & 0.27 & 0.41 & 0.38 & 1.16 & --\\
480 & 20 & $3$ & 0.54 & 0.98 & 0.66 & 0.88 & --\\
480 & 20 & $8$ & 0.15 & 0.38 & 0.27 & 0.37 & --\\
480 & 100 & $3$ & 1.14 & 1.70 & 1.28 & 3.09 & --\\
480 & 100 & $8$ & 0.23 & 0.46 & 0.35 & 1.17 & --\\
480 & 400 & $3$ & 13.87 & 14.56 & 14.05 & 28.77 & --\\
480 & 400 & $8$ & 0.55 & 0.87 & 0.72 & 4.28 & --\\
30 & 400 & $\text{random}$ & 0.11 & 1.16 & 1.07 & 0.38 & 23.85\\
30 & 1600 & $\text{random}$ & 0.17 & 2.00 & 1.87 & 0.91 & 22.59\\
\bottomrule
\end{tabular}
\caption{Median total single-thread CPU time in milliseconds. Each entry
is the median, across 30 datasets, of the median of five repetitions per
dataset. H-EM, Vertex, and Grid + local include the common initial EM fit and
all subsequent responsibility searches and EM runs; Vertex restricts each responsibility update
to simplex vertices, and Grid + local uses grid search followed by local numerical
optimization. Hartigan + EM starts from the common initial partition and includes
both stages. The Grid + local procedure is run only in the six settings used
for the restart comparison. ``Random'' denotes independent $N(0,I_d/10)$
component means.}
\label{tab:runtime-comparison}
\end{table}

\bibliographystyle{plainnat}
\begingroup
\small\sloppy\hbadness=10000
\Urlmuskip=0mu plus 1mu\relax
\bibliography{references}
\endgroup

\end{document}